\documentclass[reprint,superscriptaddress,amsmath,amssymb]{revtex4-2}
\usepackage{graphicx}
\usepackage{bm}
\begin{document}

\title{Resolution Limit of Contrastive Learning on Thermal Hardware}

\author{Chi Zhang}
\affiliation{Department of Complexity Science and Engineering, Graduate School of Frontier Sciences, The University of Tokyo, Kashiwa, Chiba 277-8561, Japan}

\begin{abstract}
Ising machines and probabilistic computers sample probability distributions through their thermal dynamics, and they can be trained in place by contrastive rules, which compare a free run with a run clamped toward a teacher. One of these rules, equilibrium propagation, was developed for machines that settle into a single state. For such machines, the bias of a finite clamp is an error to be removed. We show that for a machine that learns a distribution, this bias is the part of the update that keeps more than one answer. Without it, the machine collapses onto the teacher's most likely outcome, or onto a unit-by-unit majority vote that the teacher may almost never produce, even if it starts from the teacher's own distribution. We find that, in equilibrium and for slow learning, equilibrium propagation with a one-sided clamp of finite strength performs maximum-likelihood inference through a noisy channel formed by the clamp. The ratio of clamp strength to temperature therefore sets the resolution of learning. On a categorical output, outcomes too rare to resolve are forgotten, and the threshold is a learning transition with critical slowing down. The thresholds can be computed from the teacher's samples before training. In the objective that the machine ascends, the bias equals the work dissipated, per unit clamp strength, when the clamp is switched on suddenly. Our results suggest that for machines that learn distributions by fluctuating, this bias is a resource rather than an error, and they recast learning in matter at finite temperature as statistical inference constrained by thermodynamics.
\end{abstract}

\maketitle

\section{Introduction}

A growing body of work moves learning out of digital computers and into physical matter~\cite{Momeni2025}. Networks of springs, flows and resistors can be trained by rules that read their own physical response, so that the network itself, and not an external computer, carries out the training~\cite{SternMurugan2023}. In equilibrium propagation~\cite{Scellier2017} and coupled learning~\cite{Stern2021}, a machine settles twice, once freely and once with its outputs clamped, or nudged, toward the answer a teacher wants. Each parameter is then updated from the difference between the two equilibria, which it can measure locally, and no external computer has to evaluate a gradient~\cite{Dillavou2022,Dillavou2024,Altman2024,Dillavou2026}. These contrastive rules now run on hardware whose computation is driven by thermal noise. Equilibrium propagation has trained a D-Wave Ising machine~\cite{Laydevant2024} and is being developed for oscillator, coherent and photonic Ising machines~\cite{Mohseni2022,Rageau2025,Gower2025,Fan2026,Yin2026,VandenAbeele2026}, while stochastic magnetic tunnel junctions and probabilistic-bit computers~\cite{Camsari2017} learn Boltzmann distributions in place~\cite{Kaiser2022,Singh2024,Niazi2024}. Because the free phase of such hardware samples a Boltzmann distribution~\cite{Bohm2022}, its natural task is to learn a distribution, the object behind generative models and behind the uncertainty of an answer, rather than a single output. The rules that train it, equilibrium propagation and coupled learning, were developed for machines that settle into a single state.

Learning a distribution by contrast is an old idea. A Boltzmann machine clamps its outputs completely, and its contrastive update is the gradient of the likelihood~\cite{Ackley1985}. Contrastive Hebbian learning carries the rule over to continuous networks~\cite{Movellan1991}, and stochastic versions of these networks learn full probability distributions~\cite{MovellanMcClelland1993}. For deterministic machines, however, the aim has been to make the update equal the gradient of a cost~\cite{Hinton1989,XieSeung2003,Scellier2017}. A clamp of finite strength $\beta$ then gives a biased estimate of this gradient. The bias has been reduced or removed by clamping symmetrically~\cite{Laborieux2021,Scellier2023}, by taking $\beta\to0$, or by complex-valued clamps~\cite{Laborieux2022}.

Hardware limits the clamp. On a quantum annealer, the effective temperature is not set by the user~\cite{Benedetti2016}, and the machine samples a Gibbs distribution only in a band of coupling strengths~\cite{Nelson2022}. Both bound $\beta/k_BT$. The clamp is also held for a finite time, as in the reverse anneal used on the D-Wave machine. The authors of that experiment report that small nudges leave the state unchanged and do not learn, and that large nudges strongly change the state of the whole network~\cite{Laydevant2024}. The work that introduced coupled learning recommended small nudges. It left two questions to future study: whether a physical network can learn a generative model, and what happens when the network does not reach equilibrium before each update~\cite{Stern2021}. On thermal hardware, the two questions arise together. It is open what such hardware, trained by a contrastive rule, actually learns: the teacher's distribution, its most likely outcome, or something else.

The answer can be far from the teacher. In one of our examples, a machine of 200 units starts from the teacher's own parameters. Under a symmetric clamp, it ends with 70\% of its probability on a single state, which the teacher produces with a probability of about $10^{-51}$. Under a one-sided clamp of the same strength, it keeps all three modes of the teacher (Sec.~\ref{sec:collapse}).

We consider a machine whose free phase samples the Boltzmann distribution of its energy. For a sample $y$ of the teacher, the clamp adds the energy $-\beta s(x,y)$, where $s$ scores the agreement of the output $x$ with the sample and $\beta$ is the clamp strength. The one-sided rule contrasts this clamped phase with the free phase. Our central result is that this rule performs maximum likelihood through the clamp when both phases reach equilibrium and the learning rate is small. The clamp acts as a noisy channel, which reports the label $y$ for an output $x$ with the probability $K_\beta(y|x)=e^{\beta s(x,y)/k_BT}/Z_s$. The mean update ascends the log-likelihood of the teacher's samples as seen through this channel,
\begin{equation}
L_\beta=\frac{k_BT}{\beta}\,E_T\ln\sum_xK_\beta(y|x)\,p(x)+{\rm const},
\label{eq:central}
\end{equation}
where $p$ is the output distribution of the machine, $E_T$ is the average over the teacher's samples, and $Z_s$ normalizes the channel (Sec.~\ref{sec:resolution}). The machine thus learns the distribution that reproduces the teacher best through the channel. The clamp strength in units of the thermal energy, $\beta/k_BT$, sets the noise of the channel and, with it, the resolution of what is learned. Four sets of results follow.

(i)~\emph{Limit to resolution.} What the channel does not resolve is forgotten. On a categorical output with $q$ outcomes, these are the outcomes rarer than $1/(e^{\beta/k_BT}+q-1)$, and at this limit forgetting slows down critically. On a continuous output, they are the directions along which the variance of the data lies below $k_BT/\beta$. For a categorical output with a bias on each outcome, learnable hidden units do not change what is kept (Sec.~\ref{sec:resolution}).

(ii)~\emph{Reducing the bias.} Relative to the gradient of a cost, the update of a finite clamp carries a bias. In the objective, the term behind this bias is the work dissipated, per unit clamp strength, when the clamp is switched on suddenly. On a machine that gives only the teacher's most likely outcome, the energy of the clamp opposes every rarer outcome, and the dissipation term is the only part of the update that favors one (Sec.~\ref{sec:cumulants}). The symmetric and the infinitesimal clamp, which are used to reduce the bias, remove this term in whole or in part. The machine then learns the teacher's most likely outcome or, when units are clamped one by one, a majority vote that the teacher itself may almost never produce (Sec.~\ref{sec:collapse}).

(iii)~\emph{Finite clamp time.} When the clamp is held for a finite time $\tau$, the update is in general not the gradient of an objective, and what is learned follows from a condition on work. One cycle, in which the clamp is switched on, held for the time $\tau$ and switched off, does a work $w$ on the machine. For reversible dynamics, a machine that can represent any output distribution has learned when the average of $e^{-w/k_BT}$ over such cycles equals one for each state that it produces. At equilibrium, this is the condition of maximum likelihood. At finite $\tau$, the collapse of (ii) persists, and the barrier that an opposing clamp has to overcome grows only as $k_BT\ln\tau$, in machines of any size. In a small machine this is the barrier between its modes, whereas a large, fully connected machine settles near the spinodal of the mode that the clamp opposes (Sec.~\ref{sec:finite}).

(iv)~\emph{Sampled networks and hardware.} In simulations, sampled Ising networks with hidden units reproduce the thresholds computed from the teacher's samples, apart from deviations for the rarest outcomes, and so does the exact equilibrium learning of a restricted Boltzmann machine with 100 hidden units. The thresholds need not follow the frequency of the outcomes, and a rare outcome can be kept at a weaker clamp than a more frequent one. A network follows equilibrium learning when its clamped phase delivers the update within the clamp time, which we quantify by the undelivered fraction of the update. Under short clamps, the restricted Boltzmann machine keeps far fewer outcomes than predicted, and its hidden units hold the outputs with fields that the clamp cannot overcome. We also give the range of $\beta/k_BT$ that published hardware reaches, and we read the two observations reported for the D-Wave machine (Sec.~\ref{sec:hardware}).

These results bear on how thermal hardware is trained. When the task is to learn a distribution, the finite clamp should not be treated as an approximation to an ideal infinitesimal one. A task that needs the most likely answer and a task that needs the distribution of answers call for different rules. In particular, under weak clamps, the regime recommended for deterministic networks~\cite{Stern2021}, a categorical output keeps all of the teacher's outcomes only if the teacher is nearly uniform [Eq.~(\ref{eq:betamin})]. The state that equilibrium learning aims at, and the clamp strength at which each outcome is kept, follow from the teacher's samples alone, and whether the clamp is held long enough can be checked on the hardware by lengthening it until the learned distribution stops changing. The results connect contrastive learning on thermal hardware with maximum-likelihood statistics and with stochastic thermodynamics.

Several ingredients of these results are known. At finite temperature, the equilibrium averages that enter the update are derivatives of a free energy~\cite{Massar2025}, and the update of a finite clamp is the gradient of a free-energy difference for any $\beta$~\cite{Litman2025}. Litman split this difference into the loss in the clamped phase and a relative entropy between the clamped and the free distribution~\cite{Litman2025}. The same quantities appear in stochastic thermodynamics, where the work done by switching on a clamp, and the part of it that is dissipated, are standard~\cite{Jarzynski1997,Kawai2007,Esposito2011}. Once the clamp is read as a channel, the learned state also follows from known statistics. The one-sided rule is the learning rule of a Boltzmann machine whose label is tied to the output by a fixed coupling~\cite{Ackley1985}. The channel of a categorical output is randomized response~\cite{Warner1965,Kairouz2016}, and that of a continuous output is the noise of probabilistic principal-component analysis~\cite{TippingBishop1999}. The present paper asks what the gradient makes the machine learn when the teacher is itself a distribution, and it compares the three rules in use.

Thermodynamic statements about learning are known in other settings. The information that a system retains without predictive value is dissipated~\cite{Still2012}, the entropy that a learning system produces bounds the information it acquires~\cite{GoldtSeifert2017}, and maximizing the work that an agent extracts from its environment selects the maximum-likelihood model~\cite{Boyd2022}. In temporal contrastive learning, the dissipation of an implicit memory improves the quality of learning and sets an energy cost~\cite{Falk2025}.

\begin{figure*}[tp]
\includegraphics[width=\textwidth]{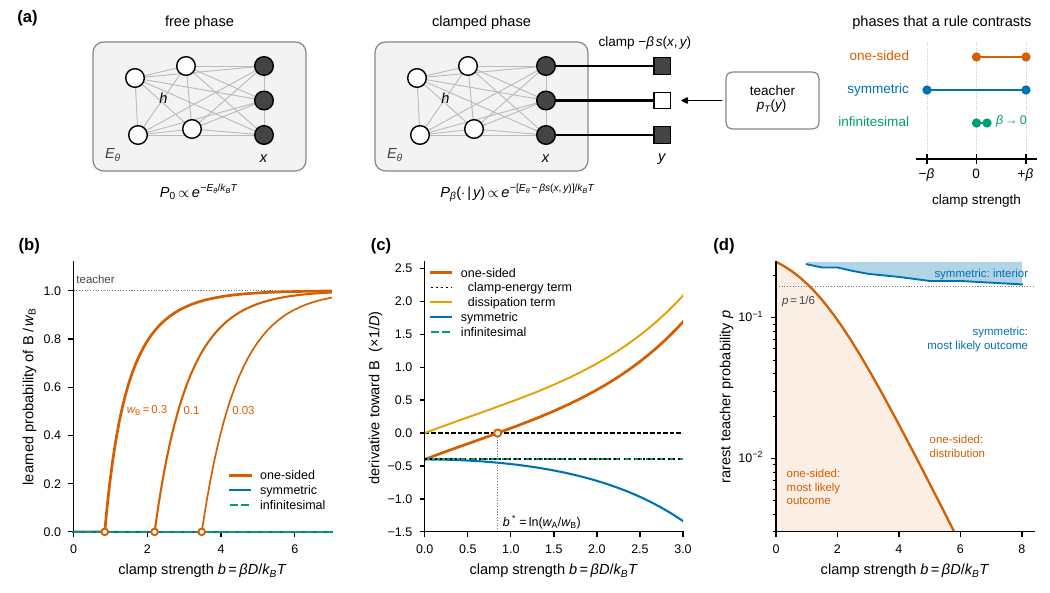}
\caption{The setup and what the three rules learn.
(a)~The machine has hidden units $h$ (open circles) and output units $x$ (filled circles). In the free phase, it samples the Gibbs distribution $P_0$ of its energy $E_\theta$. In the clamped phase, the energy $-\beta s(x,y)$ pulls the outputs toward a sample $y$ of the teacher (squares). Right, the clamp strengths of the two phases that each rule contrasts.
(b)~A machine with two outcomes, A and B, and a teacher that produces B with probability $w_{\rm B}$: learned probability of B, divided by $w_{\rm B}$, against the clamp strength $b=\beta D/k_BT$, for three values of $w_{\rm B}$. Under the one-sided rule, B is kept above the threshold $b^*=\ln(w_{\rm A}/w_{\rm B})$ (circles), and its learned probability approaches $w_{\rm B}$ as the clamp grows [Eq.~(\ref{eq:deconv})]. Under the symmetric and the infinitesimal rule, the machine gives only A at every clamp strength.
(c)~Derivative of the mean update toward B when the machine sits on A, in units of $D$, for $w_{\rm B}=0.3$. The one-sided derivative is the sum of a clamp-energy term, which opposes B, and a dissipation term, which supports it; it changes sign at $b^*$. The symmetric and infinitesimal derivatives stay negative.
(d)~What is learned on a categorical output with $q=4$ and teacher $(1-3p,p,p,p)$. Line, the limit to resolution $p_{\min}=1/(e^{b}+q-1)$. The one-sided rule learns the deconvolved distribution above the line and collapses onto the most likely outcome below it (shaded). The symmetric rule collapses except in the blue strip, where the exact mean flow started from the teacher reaches a state sharpened toward the most likely outcome (Sec.~\ref{sec:collapse}).}
\label{fig:1}
\end{figure*}

\section{Contrastive learning on thermal hardware}
\label{sec:setup}

We model thermal hardware as a machine with visible units $x$, which carry its output, hidden units $h$, and an energy $E_\theta(x,h)=-\theta\cdot\phi(x,h)$ that is linear in its parameters $\theta$ (Fig.~\ref{fig:1}a). When it runs freely, the machine samples the Gibbs distribution $P_0\propto e^{-E_\theta/k_BT}$. To train it on a teacher distribution $p_T(y)$, we draw a sample $y$ from the teacher and clamp the outputs toward it by adding the energy $-\beta s(x,y)$. Here $s$ scores the agreement of the output with the sample, and $\beta$ is the clamp strength. The clamped machine then samples $P_\beta(\cdot\,|\,y)\propto e^{-[E_\theta(x,h)-\beta s(x,y)]/k_BT}$.

For discrete outputs we use two forms of $s$, which cover the hardware discussed here. The first is a categorical, or Potts, clamp $s=D\,[x=y]$, which rewards the one output that equals the sample. We set $D=1$ unless stated otherwise. The second is a unit-by-unit clamp $s=\sum_iy_ix_i$ for units $x_i=\pm1$. It pushes every output unit toward its target value, as on the Ising machine of Ref.~\cite{Laydevant2024}.

Through most of the paper we follow one example (Fig.~\ref{fig:1}b,c). The machine has two outcomes, A and B, the clamp is categorical, and the teacher produces A with probability $w_A=0.7$ and B with probability $w_B=0.3$. We write $b=\beta D/k_BT$ for the clamp strength in units of the thermal energy. For a clamp of unit scale, such as $s=\sum_iy_ix_i$, this is $b=\beta/k_BT$.

A contrastive rule compares the two phases. We consider three such rules (Fig.~\ref{fig:1}a). In the one-sided rule of equilibrium propagation~\cite{Scellier2017}, the parameters move by
\begin{equation}
\Delta\theta=\frac{\alpha}{\beta}\big[\langle\phi\rangle_\beta-\langle\phi\rangle_0\big],
\label{eq:onesided}
\end{equation}
where $\langle\cdot\rangle_\beta$ is an average over the clamped phase and $\langle\cdot\rangle_0$ over the free phase. In the symmetric rule, the free phase is replaced by a clamp of opposite sign, $\Delta\theta=(\alpha/2\beta)[\langle\phi\rangle_{+\beta}-\langle\phi\rangle_{-\beta}]$~\cite{Laborieux2021,Scellier2023}, and the infinitesimal rule is the limit $\beta\to0$ of either. Coupled learning~\cite{Stern2021} takes the same contrast between a clamped and a free state, but it holds the outputs at values displaced toward the target instead of adding a clamp energy.

We use three assumptions. Assumption~1: both phases are at Gibbs equilibrium, with the same $\theta$ and the same temperature, and the clamp enters only through the energy $-\beta s(x,y)$. The hidden units are arbitrary. Assumption~2: learning is slow. More precisely, the learning rate $\alpha\to0$ at fixed $t=\alpha n$ after $n$ updates~\cite{KushnerYin2003}, and the parameters then follow the mean of Eq.~(\ref{eq:onesided}) over teacher samples and over the samples of each phase. In Sec.~\ref{sec:finite} we replace Assumption~1 by a clamp held for a finite time $\tau$, whereas we keep Assumption~2 throughout. Where we read the objective as a likelihood, we also use Assumption~3: the normalization $Z_s(x)=\sum_ye^{\beta s(x,y)/k_BT}$ does not depend on $x$. Both the categorical and the unit-by-unit clamp satisfy it.

Switching on the clamp does work on the machine. At that moment the state is still distributed as $P_0$, and the clamp therefore does the work $W=-\beta s(x,y)$. The machine then relaxes to $P_\beta(\cdot\,|\,y)$ and releases the free energy $\Delta F_\beta(y)=F_0-F_\beta(y)$. For this sudden switch, the Jarzynski equality reads~\cite{Zwanzig1954,Jarzynski1997}
\begin{equation}
\Delta F_\beta(y)=k_BT\ln\big\langle e^{-W/k_BT}\big\rangle_0=k_BT\ln\big\langle e^{\beta s(x,y)/k_BT}\big\rangle_0.
\label{eq:jarzynski}
\end{equation}
The work dissipated in the relaxation is $\langle W\rangle_0+\Delta F_\beta(y)=k_BT\,D_{\rm KL}\big(P_0\,\|\,P_\beta(\cdot\,|\,y)\big)$, which is $k_BT$ times the relative entropy between the free and the clamped distribution~\cite{Kawai2007}. Expanding Eq.~(\ref{eq:jarzynski}) in $\beta$ generates the cumulants $\kappa_n(y)$ of $s(\cdot,y)$ under the free distribution, which we call the cumulants of the clamping work.

What is learned depends on three choices: the rule, the form of the clamp, and whether the clamped phase reaches equilibrium. Sections~\ref{sec:resolution}--\ref{sec:collapse} assume equilibrium. Section~\ref{sec:resolution} derives the objective of the one-sided rule (Sec.~\ref{sec:ml}) and its consequences for a categorical output (Secs.~\ref{sec:limit}--\ref{sec:hidden}), for a unit-by-unit clamp (Sec.~\ref{sec:unitclamp}) and for a continuous output (Sec.~\ref{sec:continuous}). Section~\ref{sec:cumulants} compares the three rules, and Sec.~\ref{sec:collapse} shows what the symmetric and the infinitesimal rule learn instead: the teacher's most likely outcome under a categorical clamp, and the majority vote under a unit-by-unit clamp. Section~\ref{sec:finite} holds the clamp for a finite time, and Sec.~\ref{sec:hardware} tests the results on sampled networks with unit-by-unit clamps. Figure~\ref{fig:1} summarizes what the three rules learn.
\begin{figure*}[tp]
\includegraphics[width=\textwidth]{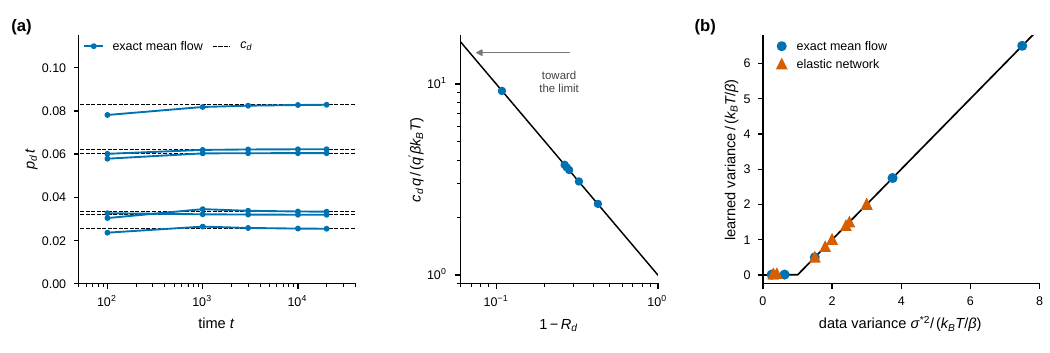}
\caption{Forgetting below the limit, and the truncation of a continuous output.
(a)~Below the limit to resolution, the probability of a removed outcome decays as $p_d\simeq c_d/t$, with $t$ the learning rate times the number of updates. Left: $p_d t$ against $t$ for six removed outcomes in four settings (exact mean flow, lines); dashed lines, the closed form $c_d$. Right: $c_d=(q'/q)\,\beta k_BT/(1-R_d)$ for $q'$ kept outcomes out of $q$, where $1-R_d$ is the gap of outcome $d$ in the Karush--Kuhn--Tucker conditions, plotted as $c_d\,q/(q'\beta k_BT)$ against $1-R_d$; the constant diverges as the outcome approaches the limit ($R_d\to1$).
(b)~Continuous output: the learned variance along each eigendirection of the data is $\max(\sigma^{*2}-k_BT/\beta,0)$, with $\sigma^{*2}$ the variance of the data along that direction. This is principal-component analysis truncated at $k_BT/\beta$. Symbols: exact mean flow (five directions) and an elastic network of 64 nodes with learned bond stiffnesses, built with the physical\_learning code (twelve directions, three teachers).}
\label{fig:2}
\end{figure*}

\section{What the one-sided rule learns}
\label{sec:resolution}

The mean update of each rule is the gradient of an objective. In this section, we identify the objective of the one-sided rule as a likelihood. The limit to resolution, the forgetting below it and the truncation of continuous outputs follow from this likelihood.

\subsection{Maximum likelihood through the clamp}
\label{sec:ml}

We start from the mean update of a single teacher sample. Under Assumption~1, $\partial_\theta F=\langle\partial_\theta E_\theta\rangle$ in each phase. The mean of Eq.~(\ref{eq:onesided}) is therefore $\alpha\,\partial_\theta\Delta F_\beta(y)/\beta$ for any parameterization and any $\beta$~\cite{Scellier2017,Litman2025}, that is, the gradient of the free energy that the clamp releases. Averaged over teacher samples, the one-sided rule thus ascends the objective $L_\beta=E_T[\Delta F_\beta(y)]/\beta$.

Under Assumption~3 we can say what this objective makes the machine learn, because the clamp then acts as a noisy channel. This channel takes an output $x$ of the machine and reports a teacher label $y$ with the probability $K_\beta(y|x)=e^{\beta s(x,y)/k_BT}/Z_s$.

\paragraph*{Theorem.}Under Assumptions~1--3, the mean update of the one-sided rule ascends, in $\theta$, the objective
\begin{equation}
L_\beta=\frac{k_BT}{\beta}\,E_T\ln\big(K_\beta\,p\big)(y)+{\rm const},
\label{eq:channel}
\end{equation}
where $p$ is the output distribution of the machine. This objective is the log-likelihood of the teacher as seen through the clamp. It is concave in $p$, and $p^*$ maximizes it if and only if
\begin{equation}
r_{p^*}(x)=E_T\exp\{[\beta s(x,y)-\Delta F_\beta(y)]/k_BT\}\le1
\label{eq:kkt}
\end{equation}
for all $x$, with equality on the support of $p^*$.

In other words, the rule fits the machine such that its outputs, passed through the channel, reproduce the teacher as well as possible. The conditions~(\ref{eq:kkt}) are the Karush--Kuhn--Tucker conditions of the problem, which are known from the theory of mixture likelihoods~\cite{Lindsay1983}. Maximum likelihood through a known noisy channel is also how classifiers are trained on noisy labels, where it is called forward correction~\cite{Patrini2017}. The conditions have a simple reading. The ratio $r_p(x)$ is the average factor by which the clamped phase over-represents the output $x$ relative to the free phase. At the optimum, no outcome is over-represented, and the kept outcomes are represented without bias.

The theorem can also be read as a statement about a Boltzmann machine. We add to the machine a label unit $y$ and couple it to the output by the fixed energy $-\beta s(x,y)$. Under Assumption~3, summing over the label returns the free machine, and the label of the enlarged machine has the distribution $K_\beta p$. The clamped phase of the one-sided rule clamps this label to a teacher sample. Up to the factor $1/\beta$, Eq.~(\ref{eq:onesided}) is therefore the learning rule of a Boltzmann machine~\cite{Ackley1985} whose only visible unit is the label and whose coupling to the label is not learned. The likelihood of Eq.~(\ref{eq:channel}) is the likelihood of that machine. Our results concern what the fixed coupling does to the output behind the label: which outcomes it keeps and how the others are forgotten. The symmetric and the infinitesimal rule are not the learning rules of such a machine, and they learn something else (Sec.~\ref{sec:collapse}).

The solution depends on the teacher and on the model family. When the teacher lies in the image of the channel, the maximizer is the teacher deconvolved by the channel. Otherwise some outcomes are removed, as we show below, and for a restricted family the learned state is a stationary point of the same likelihood within the family, which a flow need not carry to the maximizer. For a categorical output with $q$ outcomes, $K_\beta$ reports the true outcome with probability $e^{\beta/k_BT}/(e^{\beta/k_BT}+q-1)$ and each of the other outcomes with probability $1/(e^{\beta/k_BT}+q-1)$. This channel is known in statistics as randomized response~\cite{Warner1965}, and in local differential privacy it is the mechanism with the privacy parameter $\varepsilon=\beta/k_BT$~\cite{Kairouz2016}. The interior solution of its deconvolution is
\begin{equation}
p^*(x)=\frac{(e^{\beta/k_BT}+q-1)\,p_T(x)-1}{e^{\beta/k_BT}-1}.
\label{eq:deconv}
\end{equation}
As $\beta\to\infty$ the channel becomes noiseless and $p^*=p_T$, which is the fully clamped Boltzmann machine~\cite{Ackley1985}.

For the two-outcome example, Eq.~(\ref{eq:deconv}) with $q=2$ gives a learned probability $0.237$ for B at $b=2$ (Fig.~\ref{fig:1}b). The machine thus underweights the teacher's $0.3$, and it reaches $0.3$ only as $b\to\infty$. Note that this underweighting is the deconvolution itself: whenever the teacher lies in the image of the channel, the maximizer satisfies $K_\beta p^*=p_T$. A readout that is coupled to the output with the same strength $\beta$ therefore returns the teacher, and in the example it reads B with probability $[1+(e^2-1)\times0.237]/(e^2+1)=0.300$.

\subsection{A limit to resolution for categorical outputs}
\label{sec:limit}

According to Eq.~(\ref{eq:kkt}), the machine removes every outcome whose teacher probability is too small for the channel. We consider a categorical output with $q$ outcomes. With all other outcomes kept, an outcome is removed when its probability lies below
\begin{equation}
p_{\min}=\frac{1}{e^{\beta/k_BT}+q-1}.
\label{eq:floor}
\end{equation}
This is the probability with which the channel reports any one wrong outcome, and it is close to $e^{-\beta/k_BT}$ for $e^{\beta/k_BT}\gg q$. A teacher whose rarest outcome has the probability $p_T^{\min}$ therefore keeps all its outcomes only if
\begin{equation}
\beta\ge\beta_c=k_BT\ln\!\big(1/p_T^{\min}-q+1\big).
\label{eq:betamin}
\end{equation}
Learnable hidden units do not change this limit as long as every outcome has its own learnable bias (Sec.~\ref{sec:hidden}). When some outcomes are already removed, the same limit applies to the remaining ones, with $q$ replaced by the number $q'$ of kept outcomes and the teacher renormalized on them (Appendix~\ref{app:proofs}). The same partition into kept and removed outcomes appears when the frequencies behind randomized responses are estimated under the constraint that they are not negative~\cite{Wang2020}.

This limit is a learning transition. The threshold $\beta_c$ separates clamps under which the rarest outcome is learned from those under which it is forgotten. For $q=2$ it is $k_BT$ times the log-odds of the teacher. In our example the threshold is $b^*=\ln(w_A/w_B)\approx0.85$ (Fig.~\ref{fig:1}b).

Figure~\ref{fig:1}d shows the limit for $q=4$. For the teacher family $(1-3p,p,p,p)$, the exact mean flow shows that the one-sided rule learns the deconvolved distribution above the limit and collapses onto the most likely outcome below it.

Below the limit, an outcome is forgotten slowly. Suppose that $q'$ of the $q$ outcomes are kept. The probability of a removed outcome $d$ then decays as
\begin{equation}
p_d(t)\simeq\frac{c_d}{t},\qquad c_d=\frac{q'}{q}\,\frac{\beta k_BT}{1-R_d}.
\label{eq:forget}
\end{equation}
Here $R_d=r_{p^*}(d)$ is the ratio of Eq.~(\ref{eq:kkt}) at the learned state, and $1-R_d$ is the gap by which outcome $d$ falls short of being kept. The derivation is short. Near the face of the simplex, the removed probabilities obey ${\rm d}\theta_d/{\rm d}t=-p_d(1-R_d)/\beta+O(p^2)$. The rule also conserves the sum of the parameters, so the kept outcomes absorb the loss as a common shift. Substituting $p_d=c_d/t$ then gives Eq.~(\ref{eq:forget}).

The gap closes at the limit, $R_d\to1$, where the constant $c_d$ diverges. Hence forgetting slows down critically at the learning transition. We integrated the exact mean flow for six removed outcomes in four settings, and in each of them $p_d t$ settles on $c_d$ (Fig.~\ref{fig:2}a). In the two-outcome example, B is forgotten as $1/t$ for $b<b^*$, and the more slowly the closer $b$ is to $b^*$.

\subsection{Hidden units and unit-by-unit clamps}
\label{sec:hidden}

When every outcome of a categorical output has its own learnable bias, learnable hidden units leave the learned state unchanged. They change only how fast a removed outcome is forgotten. The clamp acts on the output alone, so that the hidden units have the same distribution given the output in the free and in the clamped phase. The output marginal then evolves as $\dot\zeta=M\,\omega$, where $\omega$ is the drift of the bare output and $M$ is a metric set by the hidden units, which the biases make positive definite (Appendix~\ref{app:families}). Such a flow is stationary only where $\omega=0$. The fixed points, the limit to resolution and the learning transition are thus those of the bare output, also for the symmetric rule and for the rules of Sec.~\ref{sec:collapse} that update only on errors.

On a machine of four Ising hidden units in a ring and one four-outcome output, for example, the hidden units make the forgetting constant about two and a half times smaller than that of the bare output (Appendix~\ref{app:families}).

\label{sec:unitclamp}

On an output of several units $x_i=\pm1$ with the clamp $s=\sum_iy_ix_i$, the channel $K_\beta$ acts on each unit separately. It flips each output unit independently with probability $1/(1+e^{2\beta/k_BT})$. The outcomes are now the joint states of the units, and the learned state is again the maximizer of Eq.~(\ref{eq:channel}). We compute it from the teacher's samples by iterating $p\leftarrow p\,r_p$, the expectation-maximization step for a known channel with positive entries~\cite{VardiLee1993}.

Which outcomes are kept now depends on their neighbors as well as on their probabilities. The channel explains a rare outcome that differs from a kept one on a single unit as a flip of the kept one, and such an outcome needs a strong clamp. An outcome that differs from all kept ones on many units is kept at a weaker clamp. For a teacher that splits a block of $d$ units between two values in proportions $w:(1-w)$ with $w<1/2$, condition~(\ref{eq:kkt}) keeps the minority value when
\begin{equation}
\beta>\frac{k_BT}{2d}\ln\frac{1-w}{w}.
\label{eq:betablock}
\end{equation}
The threshold thus falls as $1/d$. For a general teacher, the outcomes are not kept in the order of their probabilities. We test this form of the limit on sampled networks in Sec.~\ref{sec:hardware}.

\subsection{Continuous outputs}
\label{sec:continuous}

The channel picture also applies to continuous outputs. We take the clamp $s(x,y)=-|x-y|^2/2$, whose channel adds Gaussian noise of variance $k_BT/\beta$ to the output, and a Gaussian output. The learned covariance is then $(\Sigma^*-k_BT/\beta)_+$, that is, the covariance $\Sigma^*$ of the data with every eigenvalue reduced by $k_BT/\beta$ and the directions below $k_BT/\beta$ removed. This is a principal-component analysis truncated at $k_BT/\beta$ (Fig.~\ref{fig:2}b), and it does not depend on how the machine is parameterized. For hardware, the clamp strength thus sets a smallest variance $k_BT/\beta$, and a direction of the data whose variance lies below it is not learned at all. A removed direction is forgotten slowly: its variance shrinks as $t^{-1/3}$ (Appendix~\ref{app:kkt}).

Elastic networks are an example with a continuous output. In an elastic network at finite temperature with learnable bond stiffnesses, the one-sided rule with this clamp descends the cost $\mathcal C_\beta=(k_BT/2\beta)\ln\det(I+\beta S)+\frac12{\rm tr}[(I+\beta S)^{-1}\Sigma^*]$, where $S$ is the response of the network. Its interior fixed points satisfy $\partial\mathcal C_\beta/\partial S=0$, which is the same truncation. To remove a direction, the network needs a set of bonds whose stiffnesses grow without bound and form a rigid substructure.

Tuned elastic networks are known to lose their function above a crossover temperature~\cite{Pisanty2026}. In a network trained by contrast, the temperature instead sets which directions are learned, and the geometry of the network enters only through the approach to the learned state. For a network of 64 nodes, built with the physical\_learning code~\cite{AndrejevicCode}, the mean flow of this rule approaches the truncated variances (Fig.~\ref{fig:2}b and Appendix~\ref{app:numerics}). The truncation matters for microscopic networks. For a clamp of stiffness $1$~pN/nm at room temperature, $k_BT/\beta$ is about $(2~{\rm nm})^2$, whereas for $1$~N/m it is below $(0.1~{\rm nm})^2$.

\section{Energy and dissipation}
\label{sec:cumulants}

The limit to resolution belongs to the one-sided rule. We now compare this rule with the symmetric and the infinitesimal one, and we ask which part of its update favors a rare outcome.

\subsection{Three rules and their objectives}

The clamp tilts the energy landscape, and the free energy that this tilt releases depends on the fluctuations of the free machine along the tilt: on their mean to first order, on their variance to second order, and so on. The three rules differ in how they weigh these orders. Under Assumptions~1 and~2, their mean updates ascend, in $\theta$, the objectives
\begin{subequations}
\label{eq:theorem}
\begin{alignat}{2}
L_\beta&=\frac{1}{\beta}E_T\big[\Delta F_\beta(y)\big]\nonumber\\
&=\sum_{n\ge1}E_T[\kappa_n]\,\frac{(\beta/k_BT)^{n-1}}{n!}&\enspace&\text{(one-sided)},\\
G_\beta&=\rlap{$\displaystyle\frac{1}{2\beta}E_T\big[\Delta F_\beta(y)-\Delta F_{-\beta}(y)\big]$}\nonumber\\
&=\sum_{n\ \rm odd}E_T[\kappa_n]\,\frac{(\beta/k_BT)^{n-1}}{n!}&\enspace&\text{(symmetric)},\\
J&=E_T[\kappa_1]=E_T\langle s(x,y)\rangle_0&\enspace&\text{(infinitesimal)}.
\end{alignat}
\end{subequations}
The closed forms hold for any $\beta$, for any exponential family with hidden units and for any clamp energy $s(x,y)$. The series follow from Eq.~(\ref{eq:jarzynski}) by an expansion in cumulants, and they converge within a finite radius (Appendix~\ref{app:proofs}). The three rules thus ascend one series in the cumulants of the clamping work, of which they keep all orders, the odd orders, or the first.

We now separate the one-sided objective into an energy and a dissipation. With the relative entropy of the sudden clamp, Eq.~(\ref{eq:jarzynski}) becomes
\begin{equation}
L_\beta=E_T\langle s\rangle_0+\frac{k_BT}{\beta}\,E_T\,D_{\rm KL}\big(P_0\,\|\,P_\beta(\cdot\,|\,y)\big).
\label{eq:split}
\end{equation}
Here the first term is the mean clamp energy, and the second is the dissipated work per unit clamp strength. In terms of the series of Eq.~(\ref{eq:theorem}), the dissipation term is its tail,
\begin{equation}
\frac{k_BT}{\beta}\,E_T\,D_{\rm KL}\big(P_0\,\|\,P_\beta\big)=\sum_{n\ge2}E_T[\kappa_n]\,\frac{(\beta/k_BT)^{n-1}}{n!}.
\label{eq:tail}
\end{equation}
Similarly, the symmetric objective can be written as
\begin{equation}
G_\beta=J+\frac{k_BT}{2\beta}\,E_T\Big[D_{\rm KL}\big(P_0\,\|\,P_\beta\big)-D_{\rm KL}\big(P_0\,\|\,P_{-\beta}\big)\Big].
\label{eq:Gsplit}
\end{equation}
It keeps the part of the dissipation that is odd under $\beta\to-\beta$, whereas the infinitesimal objective keeps none of it.

We conclude that the three rules share the energy term $J$, and that the bias of each rule is the part of one dissipation series that it keeps. Unlike $L_\beta$, the symmetric objective $G_\beta$ is not concave in $p$, so that removing the even orders changes what is learned.

What we call the dissipation is the relative entropy $D_{\rm KL}(P_0\|P_\beta)$ in units of $k_BT$. Under Assumption~1 the update depends only on the free and the clamped equilibrium distributions, and a quasistatic switch, which dissipates almost nothing, would give the same update. The relative entropy is dissipated as work when the clamp is added suddenly to a machine in its free state. Equilibrium propagation applies the clamp in this way by definition, and so does the reverse anneal of Ref.~\cite{Laydevant2024}. Once the equilibrium of Assumption~1 is relaxed, as in Sec.~\ref{sec:finite}, the update depends on the work that is actually dissipated within the clamped phase.

\subsection{Energy and dissipation at a vertex}

The three rules differ most clearly on a machine that has settled on one outcome A, the vertex $p=\delta_A$ of the simplex. We ask whether the mean update moves probability from A to another outcome B. We write $\Delta s(y)=s(A,y)-s(B,y)$ for the clamp energy that B loses relative to A on the teacher sample $y$, and $W_{AB}(y)=\beta\Delta s(y)/k_BT$ for the difference between the clamping work on B and on A, in units of $k_BT$. The directional derivatives of the three objectives toward B are
\begin{subequations}
\label{eq:vertex}
\begin{gather}
\frac{k_BT}{\beta}\Big[\big\langle e^{-W_{AB}}\big\rangle_T-1\Big],\\
\frac{k_BT}{\beta}\big\langle\sinh(-W_{AB})\big\rangle_T,\\
-\langle\Delta s\rangle_T
\end{gather}
\end{subequations}
for the one-sided, symmetric and infinitesimal rules, where $\langle\cdot\rangle_T$ is the average over teacher samples. As in Eq.~(\ref{eq:split}), the one-sided derivative is the sum of an energy term and a dissipation term,
\begin{equation}
-\langle\Delta s\rangle_T+\frac{k_BT}{\beta}\big\langle e^{-W_{AB}}-1+W_{AB}\big\rangle_T .
\label{eq:vertexsplit}
\end{equation}

The two terms have opposite roles. When A is the outcome of lowest clamp energy, $\langle\Delta s\rangle_T>0$ and the energy term opposes every other outcome. The dissipation term, by contrast, is never negative and always favors B (Fig.~\ref{fig:1}c). It also grows with the clamp strength, because a teacher sample that favors B, with $\Delta s<0$, multiplies the weight of B by $e^{-\beta\,\Delta s/k_BT}=e^{-W_{AB}}$. As a result, the dissipation term grows exponentially while the energy term stays fixed, and under a strong enough clamp the update moves toward any outcome that some teacher samples favor.

The update moves toward B when the dissipation term of B outweighs the clamp energy that B loses:
\begin{equation}
\text{the update moves toward B}\iff\big\langle e^{-W_{AB}}\big\rangle_T>1.
\label{eq:criterion}
\end{equation}
The Boltzmann factor of the clamp energy that B gains, averaged over the teacher's samples, must then exceed one. The left-hand side is the ratio $r_p(B)$ of Eq.~(\ref{eq:kkt}) at the vertex, where $\Delta F_\beta(y)=\beta s(A,y)$. The criterion, the limit~(\ref{eq:floor}) and the threshold~(\ref{eq:betablock}) are thus the same condition~(\ref{eq:kkt}) in three settings. Because $L_\beta$ is concave, the vertex is the maximizer if and only if the update moves toward no other outcome. For the update to move toward B, $\beta/k_BT$ must thus exceed the positive root of the cumulant generating function $\ln\langle e^{-\lambda\Delta s}\rangle_T$ of $\Delta s$ over the teacher's samples. For two noiseless modes with weights $w_A>w_B$ and $\Delta s=\pm D$, this threshold is $\beta D/k_BT=\ln(w_A/w_B)$: the clamp must outweigh the teacher's log-odds.

In contrast, the updates of the other two rules never move toward B. For the same noiseless pair, the symmetric derivative is $(k_BT/\beta)(w_B-w_A)\sinh(\beta D/k_BT)<0$ for every $\beta$, and the infinitesimal one is $-(w_A-w_B)D$.

In the example of Fig.~\ref{fig:1}, the one-sided derivative is $(0.7e^{-b}+0.3e^{b}-1)/b$ in units of $D$. It changes sign at the threshold $b^*$ of Sec.~\ref{sec:resolution}, where the dissipation term overtakes the energy term (Fig.~\ref{fig:1}c).

\begin{figure*}[tp]
\includegraphics[width=\textwidth]{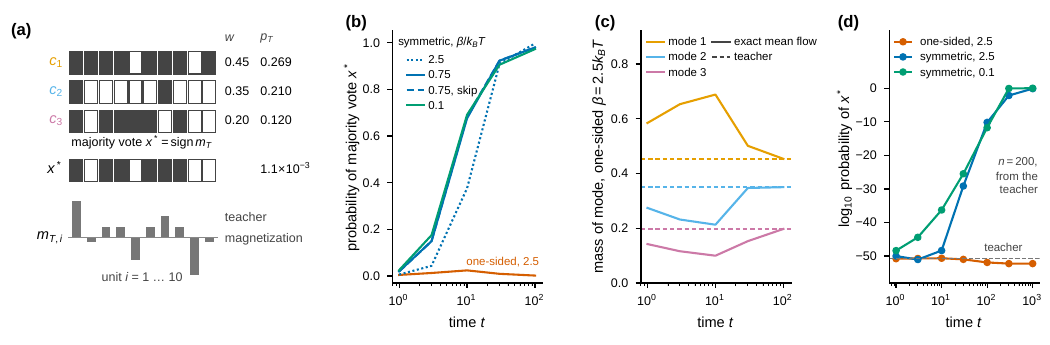}
\caption{Symmetric clamps collapse onto the majority vote.
(a)~Teacher on ten $\pm1$ units, a mixture of three product modes with centers $c_1,c_2,c_3$ (filled squares, $+1$); $p_T$ is the teacher probability of each center. The majority vote $x^*={\rm sign}\,m_T$, built unit by unit from the teacher magnetization $m_{T,i}$ (bars), lies between the modes and has teacher probability $1.1\times10^{-3}$.
(b)~Probability of $x^*$ during learning under unit-by-unit clamps on a restricted Boltzmann machine, against $t$, the learning rate times the number of updates. Lines, exact mean flow. Symmetric clamps at three strengths, one of them also with a skip rule (dashed), drive the machine onto $x^*$; the one-sided clamp at $\beta=2.5\,k_BT$, the strength of the strongest symmetric clamp, leaves it empty.
(c)~The one-sided run of (b): mass of each mode. Dashed lines, the teacher's mode masses.
(d)~The teacher of (a) enlarged to $n=200$ units: $\log_{10}$ of the probability of $x^*$ under the mean flows of the machine of (b), started from the teacher's parameters. Both phases are computed exactly, and the teacher is averaged over 2000 samples. Dashed, the teacher's $p_T(x^*)$. The one-sided clamp at $\beta=2.5\,k_BT$ keeps the three modes. Under the symmetric clamps, the probability of $x^*$ rises by $t=1000$ to $0.70$ at the same strength and to $0.95$ at $0.1\,k_BT$. Parameters of all panels are given in Appendix~\ref{app:numerics}.}
\label{fig:3}
\end{figure*}

\section{Reducing the bias can collapse the learned distribution}
\label{sec:collapse}

Without the dissipation, only the energy term of Eq.~(\ref{eq:split}) remains, and this term prefers whatever the teacher produces most often. We first treat the infinitesimal clamp, which removes all of the dissipation, and then the symmetric clamp, which removes its even orders.

The infinitesimal rule keeps only the first cumulant. Its objective $J=E_T\langle s(x,y)\rangle_0$ is linear in the output distribution, and its maximum therefore lies at a vertex of the simplex,
\begin{equation}
x^*=\arg\max_x E_T\,s(x,y).
\label{eq:argmax}
\end{equation}
This vertex is the single answer with the highest expected score. The collapse thus follows from the objective itself, and following the exact gradient of $J$, as infinitesimal equilibrium propagation or backpropagation through time would~\cite{Ernoult2019}, leads to the same result (Appendix~\ref{app:symmetric}).

Which vertex is reached depends on the clamp. For a categorical clamp, $x^*$ is the teacher's most likely outcome. On a generative task, where the output is the joint state of many units, the machine then collapses onto the single most likely joint outcome. For a unit-by-unit clamp, $J=m_T\cdot\langle x\rangle_0$, where $m_T$ is the teacher's magnetization. In this case $x^*={\rm sign}\,m_T$ is the majority vote over units. It takes the teacher's more likely value on each unit separately, and it need not be any of the teacher's modes, just as the sequence of most probable symbols differs in general from the most probable sequence~\cite{Sourlas1994}.

The symmetric rule keeps the odd cumulants. One might expect these to carry part of the effect of the dissipation. On a binary output, however, the rule collapses for every $\beta$, because the vertex derivative in Eq.~(\ref{eq:vertex}), $(k_BT/\beta)\langle\sinh(-W_{AB})\rangle_T$, is negative whenever the machine sits on the teacher's more likely outcome. In the two-outcome example, both the symmetric and the infinitesimal rule therefore end on A for every clamp strength: the teacher answers B in 30\% of its samples, and the machine answers A every time.

On a categorical output with $q>2$, the symmetric rule collapses for weak clamps. When the clamp is strong and the teacher nearly flat, an interior attractor appears beside the collapsed vertex. As Fig.~\ref{fig:1}d shows for $q=4$, this happens only in a narrow strip near the flat teacher. The strip requires $\max_cp_T(c)<1/2$ at every clamp strength, and its lower edge approaches $p=1/6$ as $\beta$ grows (Appendix~\ref{app:symmetric}). Even inside the strip, the interior state is sharpened toward the most likely outcome, and the collapsed vertex remains attracting.

Hardware often updates only when the machine errs. The Ising machine of Ref.~\cite{Laydevant2024}, for example, skips the clamped phase when the free sample is already right. Such a skip rule reweights the teacher by the machine's own error rate. On a binary output with a symmetric clamp, a machine that waits for $k$ errors before it updates learns the teacher's log-odds divided by $k$, for any $\beta$ (Appendix~\ref{app:gates}). Waiting for one error thus returns the teacher itself, whereas updating on every sample gives the collapse.

For unit-by-unit clamps, $G_\beta$ equals $J^*=\|m_T\|_1$ at the majority vote for every $\beta$, and product families collapse onto the majority vote for any finite $\beta$. In more general families the symmetric clamp can leave the majority vote. In the teachers we computed, however, this happens only when the majority vote is weakly supported (Appendix~\ref{app:symmetric}).

We illustrate the collapse onto the majority vote with a ten-unit teacher built from three product modes. Its majority vote is the midpoint of two of the modes and has teacher probability $1.1\times10^{-3}$. On a restricted Boltzmann machine trained on this teacher, symmetric clamps drive the machine onto the majority vote at weak and at strong clamps alike, whereas the one-sided clamp keeps the three modes (Fig.~\ref{fig:3}a--c). A skip rule that omits the update when the free sample already equals the teacher sample on all ten units does not stop the collapse.

The same happens at a size where the teacher essentially never produces the majority vote. We enlarged the teacher to $n=200$ units, for which $p_T(x^*)\approx10^{-51}$, and started the mean flow from the teacher's own parameters, with both phases computed exactly and the teacher averaged over 2000 samples (Fig.~\ref{fig:3}d). Under the one-sided clamp, the machine keeps the three modes. Under a symmetric clamp of the same strength, it first gathers its mass into a single mode and then moves onto the majority vote, which has a probability of $0.70$ at $t=1000$. A weaker symmetric clamp leads to the same state. In both cases, the states of the machine at $t=1000$ lie within one unit of $x^*$ on average, whereas the nearest center of the teacher lies 36 units away. By keeping every cumulant, the one-sided rule separates the modes once the clamp outweighs the teacher's log-odds, as in the threshold of Eq.~(\ref{eq:betablock}). This describes the maximizer of the likelihood. At fixed clamp strengths of $0.5$ and $1.0\,k_BT$, a flow started from small random parameters loses the third mode and does not recover it, whereas started from the teacher's parameters it keeps the three modes (Appendix~\ref{app:numerics}).

\begin{figure*}[tp]
\includegraphics[width=\textwidth]{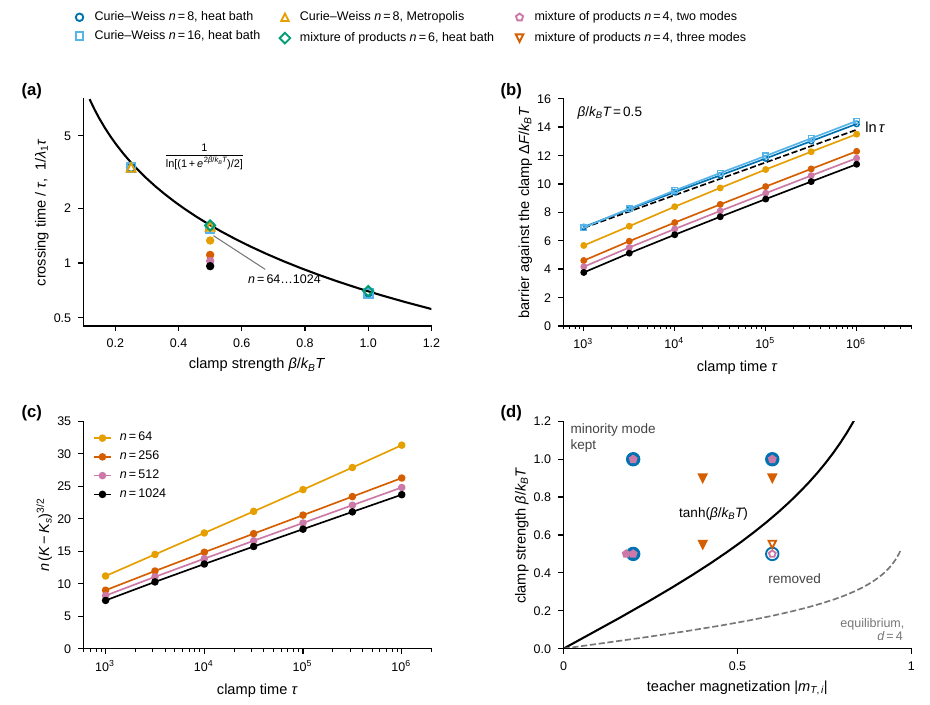}
\caption{The clamp time limits the barrier against the clamp. Exact master equations, one-sided unit-by-unit clamps, $k_BT=1$; symbols identify the machine as in the legend.
(a)~Teacher with two mirror modes of equal weight. Crossing time of the learned machine under the opposing clamp, $1/\lambda_1$, divided by the clamp time, at $\tau=10^6$, for Curie--Weiss machines and for a mixture-of-products machine whose modes are exchanged through a hidden unit. Line, Eq.~(\ref{eq:crossing}) for sharp modes. Filled circles, Curie--Weiss machines of 64, 256, 512 and 1024 units (top to bottom) at $\beta/k_BT=0.5$, which cross faster.
(b)~Free-energy barrier that the opposing clamp has to overcome in the learned Curie--Weiss machines, against the clamp time in sweeps, at $\beta/k_BT=0.5$, for 8 and 16 units (open symbols) and 64 to 1024 units (filled, colors as in c). Dashed, $\ln\tau$.
(c)~Distance of the learned coupling $K=nJ$ above the mean-field spinodal $K_s$ of a mode held against the clamp, as $n(K-K_s)^{3/2}$, against the clamp time. Its linear growth in $\ln\tau$ gives Eq.~(\ref{eq:spinodal}).
(d)~Fate of a minority mode at the longest clamp time computed, against the teacher's magnetization $|m_{T,i}|$ on the units that tell the modes apart and the clamp strength. Filled, the minority mode is kept; open, it is removed. Solid line, Eq.~(\ref{eq:survival}); dashed, the equilibrium condition $w_Be^{2bd}>w_A$ for two noiseless modes that differ on $d=4$ units. Machines, teachers and the criterion for a kept mode are given in Appendix~\ref{app:numerics}.}
\label{fig:4}
\end{figure*}

\section{Finite clamp time}
\label{sec:finite}

In hardware the clamped phase starts from the state that the free phase left and lasts a finite time $\tau$, the clamp time. On the Ising machine of Ref.~\cite{Laydevant2024}, for example, it is a reverse anneal. Coupled learning has been studied beyond the quasistatic limit, where the physical relaxation is not complete between updates~\cite{Stern2022}. Here we ask how a finite clamp time changes what is learned. We keep Assumption~2, and the clamps of this section have unit scale, so that $b=\beta/k_BT$.

Some results of Secs.~\ref{sec:resolution}--\ref{sec:collapse} hold for any clamp time, and others only at equilibrium. The collapse under the symmetric and the infinitesimal clamp holds for any clamp time. So does the limit to resolution of a categorical output, which a finite clamp time changes only under pairwise dynamics (Sec.~\ref{sec:onestep}). The thresholds of an output of several units (Sec.~\ref{sec:unitclamp}), by contrast, were derived at equilibrium. A network follows equilibrium learning when its clamped phase delivers the update within the clamp time, which we quantify in Sec.~\ref{sec:finiteupdate} and test in Sec.~\ref{sec:hardware}. For two mirror modes, we derive what is learned when it does not (Secs.~\ref{sec:barrier} and~\ref{sec:keptmodes}).

\subsection{The update at a finite clamp time}
\label{sec:finiteupdate}

We let the clamped phase start from a free sample and evolve for a time $\tau$ under any dynamics that leaves $P_\beta(\cdot\,|\,y)$ stationary. The distribution read out at the end is
\begin{subequations}
\label{eq:finiteclamp}
\begin{align}
\rho_\tau(x)&=P_\beta(x)\,\frac{E\big[u(\hat x_\tau)\,\big|\,\hat x_0=x\big]}{\langle u\rangle_\beta},\\
\langle\phi\rangle_{\rho_\tau}&=\frac{\langle\phi(x_0)\,u(\hat x_\tau)\rangle_\beta}{\langle u\rangle_\beta}.
\end{align}
\end{subequations}
Here $u=e^{-bs}$ is the Boltzmann factor of the work of removing the clamp, and $\hat x$ is the time-reversed process in clamped equilibrium, which for reversible dynamics is the clamped dynamics itself. The update is thus a correlation between the statistics at one end of a clamped trajectory and the work factor at the other, a path-ensemble average of the kind that underlies the fluctuation theorems~\cite{Crooks2000}. For reversible dynamics, each relaxation eigenmode of the clamped machine enters the update with the factor $1-e^{-\lambda_k\tau}$. Fast eigenmodes deliver their full equilibrium signal, whereas slow eigenmodes deliver only the fraction $\lambda_k\tau$ of it (Appendix~\ref{app:finite}).

The same factors measure how much of the update a clamp delivers within its time. We write $U_\tau(y)=\langle\phi\rangle_{\rho_\tau}-\langle\phi\rangle_0$ for the update that a teacher sample $y$ delivers within the clamp time, and $U_\infty(y)=\langle\phi\rangle_\beta-\langle\phi\rangle_0$ for its equilibrium value. The undelivered fraction is $\gamma_\tau=E_T|U_\infty-U_\tau|/E_T|U_\infty|$, where $|\cdot|$ is the Euclidean norm over the statistics $\phi$. It equals one at $\tau=0$ and vanishes as $\tau\to\infty$. Each eigenmode enters it with the weight with which it enters the update, so that a slow eigenmode that carries no update does not count. On a machine that equilibrium learning has brought to its learned state, $E_TU_\infty=0$, and the mean update of a finite clamp is $E_T(U_\tau-U_\infty)$. The finite clamp thus pushes the equilibrium-learned machine away with the part of the update that it has not delivered, and the size of this push is at most $\gamma_\tau E_T|U_\infty|$.

By the time of the readout, the machine has dissipated only the work~\cite{Esposito2011} $W_{\rm diss}(\tau)=D_{\rm KL}(P_0\|P_\beta)-D_{\rm KL}(\rho_\tau\|P_\beta)$, in units of $k_BT$. This is the functional of contrastive divergence~\cite{Hinton2002} with the model and the data exchanged, a functional that has been read thermodynamically before~\cite{Salazar2017}. As in contrastive divergence, the update is not the gradient of the functional. It equals $k_BT$ times the gradient of $b\langle s\rangle_0+W_{\rm diss}(\tau)$ plus a remainder, and on a machine with ten parameters the remainder is larger than the update itself (Appendix~\ref{app:finite}).

The learned state therefore maximizes no objective in general, and we characterize it by a condition on the clamping cycle. In one cycle, the clamp is switched on when the machine is in a state $x$, the machine relaxes for a time $\tau$ to a state $\hat x_\tau$, and the clamp is switched off. The work done on the machine is $w=\beta[s(\hat x_\tau,y)-s(x,y)]$. By the Jarzynski equality, $e^{-w/k_BT}$ averages to one over all cycles of any machine. A fully expressive machine with reversible dynamics has learned when this average equals one for each starting state $x$ that it produces, taken separately [Eq.~(\ref{eq:rtau})]. This is condition~(\ref{eq:kkt}) at a finite clamp time.

\label{sec:onestep}
At a vertex, a finite clamp time does not keep an outcome that the equilibrium rule removes. We consider an outcome B reached in one step from the vertex, such as any outcome of a single categorical output or a single flipped unit. For such an outcome, the finite clamp time multiplies the vertex criterion of Eq.~(\ref{eq:criterion}) by a positive factor,
\begin{equation}
r_\tau(B)-1=\big(1-e^{-\Gamma\tau}\big)\Big(\big\langle e^{-W_{AB}}\big\rangle_T-1\Big),
\label{eq:onestep}
\end{equation}
where $r_\tau(B)$ is the average of Sec.~\ref{sec:finiteupdate} over the cycles that start at B [Eq.~(\ref{eq:rtau})], and $\Gamma$ is the rate of the step. This relation is exact, and the symmetric and infinitesimal derivatives acquire the same factor. The collapse onto the most likely outcome and onto the majority vote therefore persists for any $\tau$.

The limit to resolution of a categorical output concerns an outcome that is removed while several others are kept, a case that Eq.~(\ref{eq:onestep}) does not cover. A finite clamp time changes this limit only under pairwise dynamics, which propose one other outcome at a time, as Metropolis and Barker updates do~\cite{Metropolis1953,Barker1965}. Even then the limit stays between $1/(e^{b}+q-1)$ at equilibrium and the lower value $1/(1+(q-1)e^{b})$ as $\tau\to0$. For $q=2$ the two values coincide. The threshold of the outcome B of our example thus stays at $b^*$ for any clamp time.

\subsection{The clamp time limits the barrier against the clamp}
\label{sec:barrier}

The two-outcome example has no barrier. We now take a teacher with two mirror modes, a pattern of the units and the same pattern with every unit flipped, a machine of several units whose parameters set the barrier between the modes, and one-sided unit-by-unit clamps. The modes of the teacher are noiseless. For such a teacher, equilibrium learning sharpens the modes without bound, and no clamp time keeps ahead of the relaxation time of the machine that equilibrium learning produces. We therefore ask for the learned state at a fixed clamp time, and we find that the clamp time limits how sharp the learned modes become. A clamp opposes the machine when the teacher sample lies in the mode that the machine is not in. At the learned state, an opposing clamp carries the machine to the other mode within the clamp time with probability
\begin{equation}
f^*=\tanh b
\label{eq:pin}
\end{equation}
when the modes of the machine are sharp, that is, when a unit is rarely flipped against its mode, even while the clamp opposes that mode. The reason is a balance between two kinds of teacher samples. Half of them lie in the mode that the machine occupies, and the clamp then deepens this mode. The other half lie in the other mode. If the clamp carries the machine across within the clamp time, it deepens the new mode as well; if not, it flattens the mode in which the machine is held, by an amount that grows as $e^{2b}$. The modes stop deepening when the two effects cancel, which happens when the machine crosses with the probability $\tanh b$ (Appendix~\ref{app:pinning}). Accordingly, the learned crossing time under the opposing clamp is
\begin{equation}
\frac{1}{\lambda_1}=\frac{\tau}{\ln[(1+e^{2b})/2]}.
\label{eq:crossing}
\end{equation}
For modes that are noisy, but less noisy than the clamp channel, which flips each unit with probability $1/(1+e^{2b})$, the probability of Eq.~(\ref{eq:pin}) is divided by the magnetization of the modes (Appendix~\ref{app:pinning}). The learned crossing times of Curie--Weiss machines of 8 and 16 units, in which all units are coupled equally, and of a mixture-of-products machine, in which a hidden unit selects the mode, follow Eq.~(\ref{eq:crossing}) (Fig.~\ref{fig:4}a).

Whatever the size of the machine, the clamp time fixes the free-energy barrier that the opposing clamp has to overcome. Because the machine has to cross within the clamp time with a probability of order one, this barrier is $k_BT\ln\tau$ up to a constant, and in Curie--Weiss machines of 8 to 1024 units it grows at this rate (Fig.~\ref{fig:4}b). What the barrier means for the machine depends on its size. In a small machine the modes stay sharp under the clamp, the barrier against the clamp differs from the barrier between the modes by a constant, and Eqs.~(\ref{eq:pin}) and (\ref{eq:crossing}) hold. In a large, fully connected machine the opposing clamp displaces the mode in which the machine is held, and the learned coupling settles just above the spinodal $K_s$ at which this mode would stop being metastable~\cite{Griffiths1966}. Near the spinodal the barrier of a mode of $n$ units vanishes as $n(K-K_s)^{3/2}$, with $K=nJ$, so that the learned coupling approaches the spinodal as
\begin{equation}
K-K_s\propto\Big(\frac{\ln(\tau/\tau_0)}{n}\Big)^{2/3}
\label{eq:spinodal}
\end{equation}
where $\tau_0$ is a microscopic attempt time (Fig.~\ref{fig:4}c and Appendix~\ref{app:pinning}). The barrier between the modes then grows with $\ln\tau$ faster than the barrier against the clamp, at a rate of order $(n/\ln\tau)^{1/3}$ in units of $k_BT$, and the crossing probability exceeds $\tanh b$ (Fig.~\ref{fig:4}a). The two regimes meet where $\ln\tau$ is of the order of $n$: a fully connected machine of many more units than $\ln\tau$ learns near the spinodal. In a machine with short-range couplings the mode would decay by nucleation instead, and Eq.~(\ref{eq:spinodal}) need not hold. For more general families, the learned state obeys a balance of forces, which we derive in Appendix~\ref{app:pinning}.

\subsection{Which modes are kept}
\label{sec:keptmodes}

With an asymmetric teacher, the weights of the modes follow from a balance of the fluxes that are carried between them within the clamp time. For sharp modes the majority mode is overestimated, and the learned state does not tend to that of the equilibrium rule as the clamp time grows, because the learned barrier grows with the clamp time and the clamped phase never equilibrates between the modes. For a teacher of weights $0.6$ and $0.4$ at $b=0.5$, for example, the learned weight of the majority mode in a Curie--Weiss machine of eight units grows with the clamp time toward $0.81$, whereas the equilibrium rule gives $0.60$. In machines of 64 to 1024 units, which learn near the spinodal at the same clamp times, the majority weight stays much closer to the teacher's (Appendix~\ref{app:pinning}). For sharp modes, a minority mode B is kept only if
\begin{equation}
|m_{T,i}|<\tanh b
\label{eq:survival}
\end{equation}
on every unit $i$ that tells A and B apart, where $m_{T,i}$ is the teacher's magnetization of unit $i$. The condition separates the minority modes that are kept from those that are removed (Fig.~\ref{fig:4}d). For two noiseless modes, $|m_{T,i}|=w_A-w_B$, and the condition reads $w_Be^{2b}>w_A$, which is the threshold of Eq.~(\ref{eq:betablock}) with $d=1$. At equilibrium the corresponding condition is $w_Be^{2bd}>w_A$ for modes that differ on $d$ units. The finite clamp time thus makes the condition $d$ times more demanding in $b$.

Section~\ref{sec:hardware} follows networks during the learning, at a finite learning time. There a network follows equilibrium learning as long as the undelivered fraction on the equilibrium-learned machine is small, and the clamp time that this requires keeps growing with the learning time wherever the teacher has outcomes that are removed.

\begin{figure*}[tp]
\includegraphics[width=\textwidth]{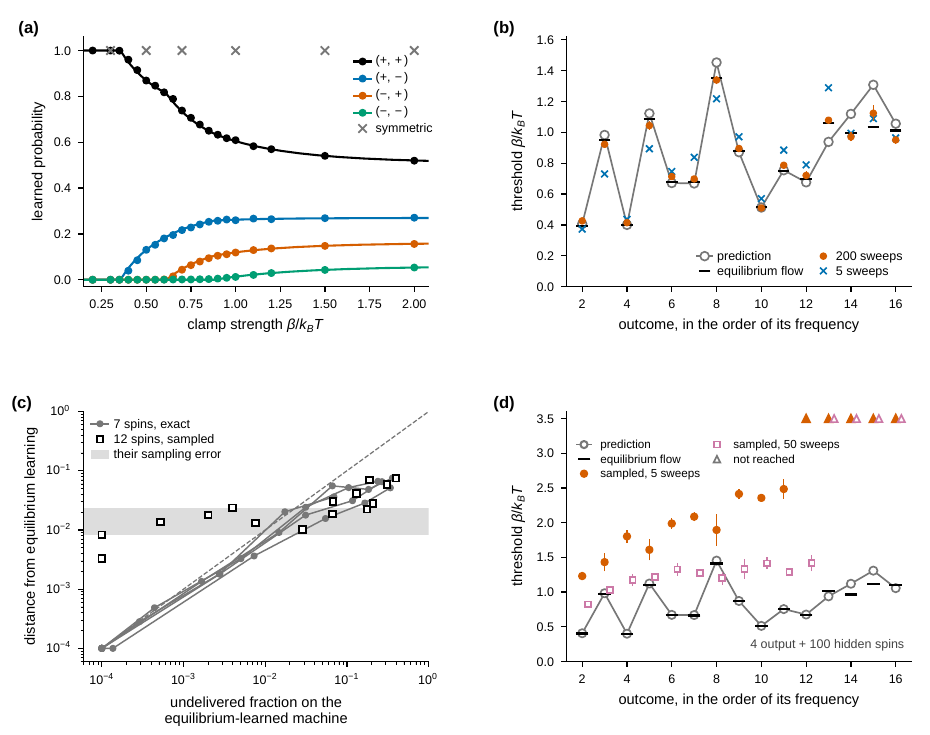}
\caption{Sampled Ising networks with hidden units (one-sided rule, unit-by-unit clamp).
(a)~Two output and four hidden spins: learned probabilities of the four outcomes against the clamp strength. Lines, maximum likelihood through the clamp channel for the teacher's 4000 samples. Circles, the sampled network with 64 teacher samples per update. Crosses, the most likely outcome under the symmetric rule. Bars are standard errors over eight learners.
(b)~Four output and eight hidden spins, teacher with 16 outcomes: threshold of each outcome but the most likely one, with the outcomes in the order of their frequency. The threshold is taken as the clamp strength at which the outcome reaches a quarter of its frequency. Open circles, the prediction from the teacher's samples. Dashes, the exact mean flow with both phases at equilibrium. Filled circles, the sampled network with a clamped phase of 200 sweeps, started from random parameters; bars are standard errors over four learners. Crosses, the sampled network with five sweeps per phase.
(c)~Networks with 16 outcomes and a clamped phase of 5 to 320 sweeps: total variation distance of the learned distribution from that of equilibrium learning, against the undelivered fraction $\gamma_\tau$ of the update on the equilibrium-learned machine (Sec.~\ref{sec:finiteupdate}). Lines, exact mean flow of a network of four output and three hidden spins at five clamp strengths. Squares, the sampled twelve-spin network of (b) with 5, 20 and 200 sweeps, at the same five clamp strengths. Shaded band, the range of the sampling errors of the squares. Dashed line, a distance equal to the undelivered fraction. Values below $10^{-4}$ on either axis are drawn at $10^{-4}$.
(d)~Restricted Boltzmann machine of four output and 100 hidden spins, teacher of (b): thresholds as in (b). Open circles, the prediction; dashes, the exact mean flow with both phases at equilibrium; filled circles, the sampled machine with five sweeps per phase; open squares, with a clamped phase of 50 sweeps; bars, standard errors over four and two learners; triangles at the top, outcomes that do not reach a quarter of their frequency in the scan.}
\label{fig:5}
\end{figure*}

\section{Sampled networks with hidden units}
\label{sec:hardware}

\subsection{A scan of the clamp strength}

The limit to resolution can be tested by scanning the clamp strength and recording where each outcome is forgotten. The prediction needs only the teacher's samples: it is the distribution that maximizes their likelihood through the channel of Sec.~\ref{sec:unitclamp}, and it contains no parameter of the machine. We tested it on sampled Ising networks with hidden units, in which both phases are sampled by heat-bath sweeps~\cite{Glauber1963}, the clamp acts unit by unit and every bias and coupling is learned (Appendix~\ref{app:numerics}). On a network of two output and four hidden spins, each outcome is kept above its predicted threshold, and the learned probabilities lie on the predicted curves (Fig.~\ref{fig:5}a). Under the symmetric rule, the same network collapses onto the most likely outcome. The noise of the update moves the thresholds toward stronger clamps: with four teacher samples per update or a single one instead of 64, the threshold of the second outcome moves up, and its probability stays below the predicted one by up to $0.07$ and $0.13$.

A network of four output and eight hidden spins, with a teacher of 16 outcomes, tests the less intuitive part of the prediction: for this teacher the predicted thresholds are not ordered by frequency (Sec.~\ref{sec:unitclamp}). With a clamped phase long enough to deliver the update, the sampled network has the thresholds of the eleven more frequent outcomes out of order in the same way as the prediction. Those of the four rarest differ from the prediction by up to $0.18$, and those of the equilibrium flow at this learning time by up to $0.27$ (Fig.~\ref{fig:5}b). The prediction also holds on a machine too large to enumerate. On a restricted Boltzmann machine of four output and 100 hidden spins, whose hidden units can be summed out, the exact equilibrium flow reproduces the predicted thresholds of the eleven more frequent outcomes, together with their order, and those of the four rarest to within $0.2$ (Fig.~\ref{fig:5}d).

\subsection{The clamp time and the undelivered fraction}
\label{sec:clamptime}

The clamp must be held long enough to deliver the update, and how long that takes depends on the machine that is being learned. For the six-spin network, five sweeps suffice: on its equilibrium-learned machines, almost all of the update is delivered within them. On the twelve-spin network, five sweeps leave a sizable part of the update undelivered, and 200 sweeps leave almost none. With five or twenty sweeps the network learns a different distribution, as energy-based models trained with short chains do~\cite{Decelle2022,Agoritsas2025}, and the order of its thresholds changes. Over a wide range of clamp times, the distance of the learned distribution from equilibrium learning grows with the undelivered fraction $\gamma_\tau$ of Sec.~\ref{sec:finiteupdate} on the equilibrium-learned machine, and it is of the same size or smaller, down to the sampling error of the sampled networks (Fig.~\ref{fig:5}c). On the machines learned with five to twenty sweeps, the undelivered fraction at their own clamp time is at most 7\%, whereas on the equilibrium-learned machines the same clamp times leave up to 40\%.

On the restricted Boltzmann machine, a short clamp does more than shift the thresholds. On its equilibrium-learned machines, five sweeps leave more than half of the update undelivered at clamps from $0.4$ to $1.5\,k_BT$. With five sweeps per phase, the sampled machine gives the most likely outcome almost exclusively for clamps up to about $1.2\,k_BT$, its thresholds lie higher than predicted by about one in $\beta/k_BT$ on average, and the five rarest outcomes are not kept anywhere in the scan (Fig.~\ref{fig:5}d). In these machines the hidden units hold each output unit with a typical field of $7$ to $46\,k_BT$, far above the clamp, so that a clamp that opposes an output cannot flip it within the clamp time. A clamped phase of 50 sweeps brings the thresholds closer to the prediction but does not reach it within the run.

The relevant time is the time the update takes to arrive, not the slowest relaxation time of the sampler. On the equilibrium-learned twelve-spin machine, most of the update arrives well before the slowest mode has relaxed at a weak clamp, and only after it at a strong clamp. Where outcomes are removed, the clamp time that equilibrium learning requires also grows with the learning time, because the machine keeps approaching the predicted thresholds: in the seven-spin network of Fig.~\ref{fig:5}c, it grows about fivefold as the learning time grows sixteenfold.

\subsection{What to measure on hardware}

The choice of the rule follows from the task. If the task is to return the most likely answer, the infinitesimal or the symmetric clamp is the right choice, because the collapse returns that answer. In diffusion models trained by symmetric equilibrium propagation~\cite{De2026}, for example, each step is a regression onto a conditional mean, and collapsing the output onto that mean is the aim. To learn a distribution, the one-sided rule is needed, with a clamp above the highest threshold among the outcomes that should be kept.

How strong the clamp can be depends on the machine. As $\beta\to\infty$, the one-sided rule becomes the learning rule of the Boltzmann machine~\cite{Ackley1985}, and the limit to resolution vanishes. Probabilistic-bit machines clamp in this way. They fix the visible units to the data and set the temperature in software~\cite{Niazi2024}. On a quantum annealer, the clamp is a field, and its strength counts in units of an effective temperature that depends on the instance and changes during learning~\cite{Benedetti2016,Benedetti2017}. The results then hold with the effective temperature in place of $T$ if both phases freeze at the same one~\cite{Amin2015}. The annealer also samples a Gibbs distribution only in a band of coupling strengths. On a D-Wave 2000Q, in the band of couplings where it samples a Gibbs distribution~\cite{Nelson2022}, a clamp field as large as the couplings has $\beta/k_BT$ between about $1.9$ and $5.1$. On a unit $x=\pm1$, this clamp separates the two values by $2\beta$, so that the limit to resolution of a binary output, $1/(1+e^{2\beta/k_BT})$, lies between about $0.02$ and $4\times10^{-5}$.

The Ising machine of Ref.~\cite{Laydevant2024} was trained to classify, and it does not test the limit to resolution. Its authors report that small nudges leave the network unchanged and that large nudges strongly change the state of the whole network. Both observations lie outside the equilibrium of Sec.~\ref{sec:setup}, because the clamped phase is a short reverse anneal that starts from the free state. In the published final parameters, for most of the training samples that the machine still answers wrongly, the local field on the output unit that the clamp has to flip exceeds the clamp strength, the same pinning that we find in our restricted Boltzmann machine after short clamps. When the clamped phase does reach the target, one update changes the energy difference between the output patterns of two classes by several times its typical value (Appendix~\ref{app:numerics}).

The thresholds can be computed from the teacher's samples before the machine is trained. For a single outcome, the threshold is $\beta_c=k_BT\lambda^*$, where $\lambda^*$ is the positive root of $\ln\langle e^{-\lambda\Delta s}\rangle_T$ (Sec.~\ref{sec:cumulants}). For a unit-by-unit clamp on several units, the thresholds of all outcomes follow by iterating $p\leftarrow p\,r_p$ (Sec.~\ref{sec:unitclamp}). They can be tested on existing Ising machines and probabilistic-bit computers by lowering $\beta$ from strong to weak and recording where each outcome is forgotten. The clamp must be lowered slowly. In our own equilibrium flow, one outcome was removed at a clamp stronger than its threshold and did not return (Appendix~\ref{app:numerics}). Such a test should also measure the undelivered fraction on the machine that it has trained. This needs no model of the machine. For each label, the statistics of the clamped phase are read once at the clamp time and once after a much longer clamp, and their difference is compared with the difference between the two phases. In our seven-spin flows, the learned distribution stays close to equilibrium learning when little of the update is undelivered on the equilibrium-learned machine (Fig.~\ref{fig:5}c). Because a short clamp trains a different machine, the undelivered fraction on the machine that a run has trained can be small even when the run is far from equilibrium learning (Sec.~\ref{sec:clamptime}). The test is therefore to repeat the scan at increasing clamp times until the learned distribution stops changing. Output units held by fields stronger than the clamp show at once that the clamp is too short.
\section{Discussion}
\label{sec:discussion}

The clamp strength in units of the thermal energy acts as the resolution of contrastive learning on thermal hardware. It sets the rarest outcome and the smallest variance that the machine keeps (Sec.~\ref{sec:resolution}). The finite clamp has been treated as an approximation to an infinitesimal one, and its bias as an error to be removed. On thermal hardware, this bias is the part of the update that lets a machine keep more than one answer. A classifier can do without it, and a machine that should represent a distribution and updates on every sample cannot, except near a flat teacher. At equilibrium, these statements depend on the machine only through the conditions of Sec.~\ref{sec:setup} and through the output distributions that it can represent, and not otherwise on its units, couplings or hidden structure. In particular, they do not depend on the size of the machine, whereas the clamp time that a network needs depends on the machine and on the learning time.

Two extensions would complete these results. The first concerns short clamps. Section~\ref{sec:finite} gives the kept modes for two mirror modes in a small machine and shows that a large machine learns near a spinodal instead. Under short clamps, the small networks of Sec.~\ref{sec:hardware} learn machines that deliver most of their update within the clamp time, whereas the large one keeps far fewer outcomes and its outputs become pinned. The thresholds of such machines for a general teacher remain to be derived, and so do the learned weights of three or more modes (Appendix~\ref{app:pinning}). The second concerns the learning time. In the seven-spin network of Sec.~\ref{sec:hardware}, the clamp time that equilibrium learning requires grows as the learning proceeds wherever outcomes are removed. How fast it grows decides how closely a given machine can approach the equilibrium thresholds.

These results suggest a broader view of learning in matter. When both phases reach equilibrium, learning is slow and the clamp is of the forms treated here, a machine that contrasts its free phase with a phase clamped at finite strength performs maximum-likelihood inference through the clamp. Thermal noise then plays two roles: it lets the machine represent a distribution by sampling it, and, measured against the clamp strength, it limits what the machine can resolve. The part of the update that keeps rare outcomes is the relative-entropy term of the objective, the work dissipated by a sudden clamp per unit clamp strength, and at a finite clamp time the learned state of a fully expressive reversible machine is fixed by a condition on the work of the clamping cycle (Sec.~\ref{sec:finiteupdate}). The same question, what a fluctuating machine learns from the rule that trains it, arises for the oscillator, coherent and photonic Ising machines that are now being trained by contrast~\cite{Rageau2025,Gower2025,Fan2026,Yin2026,VandenAbeele2026}, whose phases need not reach Gibbs equilibrium, and for probabilistic computers~\cite{Kaiser2022,Singh2024,Niazi2024} whenever their outputs are clamped at finite strength. The noisy channel of Sec.~\ref{sec:resolution} gives a starting point for answering it.

\section*{AI Use Disclosure}
The author used Claude Opus 4.6 (Anthropic) to edit the language of the manuscript, to check parts of the derivations, and to suggest numerical simulations. The tool also assisted in writing, revising and running the simulation code. Claude Opus 5.5 (Anthropic) was used in the final preparation of the manuscript to check numerical values and to correct one passage accordingly. The author directed this use, checked the output, and takes full responsibility for the content of this paper.

\appendix
\section{Proofs}
\label{app:proofs}

\emph{Mean update.} Write $Z_0=\sum_{x,h}e^{-E_\theta/k_BT}$ and $Z_\beta(y)=\sum_{x,h}e^{-[E_\theta-\beta s(x,y)]/k_BT}$, so that $F_0=-k_BT\ln Z_0$ and $F_\beta(y)=-k_BT\ln Z_\beta(y)$. Under Assumption~1, $\partial_\theta F_0=\langle\partial_\theta E_\theta\rangle_0=-\langle\phi\rangle_0$ and $\partial_\theta F_\beta(y)=-\langle\phi\rangle_\beta$, and hence the mean of Eq.~(\ref{eq:onesided}) over the samples of the two phases is $(\alpha/\beta)\,\partial_\theta\Delta F_\beta(y)$, for any $\beta$. For an energy that is not linear in $\theta$, $\phi$ is replaced by $-\partial_\theta E_\theta$ throughout. Under Assumption~2 the parameters follow the average over teacher samples, ${\rm d}\theta/{\rm d}t=\partial_\theta L_\beta$, and the symmetric rule gives ${\rm d}\theta/{\rm d}t=\partial_\theta G_\beta$ in the same way.

\emph{Cumulant series.} With $\lambda=\beta/k_BT$, $\Delta F_\beta(y)=k_BT\ln\langle e^{\lambda s}\rangle_0=k_BT\sum_{n\ge1}\kappa_n(y)\lambda^n/n!$. The series converges for $|\lambda|$ smaller than the modulus of the zero of $\langle e^{\lambda s}\rangle_0$ nearest to the origin in the complex plane, and Eq.~(\ref{eq:theorem}) follows term by term. The closed forms $L_\beta=E_T[\Delta F_\beta]/\beta$ and $G_\beta=E_T[\Delta F_\beta-\Delta F_{-\beta}]/2\beta$ hold for every $\beta$. The difference $\Delta F_\beta-\Delta F_{-\beta}$ cancels the even orders, and the limit $\beta\to0$ of either objective leaves $\kappa_1$.

\emph{Energy and dissipation.} Since $\ln[P_0/P_\beta(\cdot\,|\,y)]=-\beta s/k_BT+\ln[Z_\beta(y)/Z_0]$, averaging over $P_0$ gives $k_BT\,D_{\rm KL}(P_0\|P_\beta)=\Delta F_\beta(y)-\beta\langle s\rangle_0$, which is Eq.~(\ref{eq:split}).

\emph{Optimality conditions.} Since $s$ depends on the machine only through its output, $\langle e^{\lambda s(x,y)}\rangle_0=\sum_xp(x)e^{\lambda s(x,y)}$, with $p$ the output distribution, and
\begin{equation}
L_\beta(p)=\frac{k_BT}{\beta}\,E_T\ln\sum_xp(x)\,e^{\lambda s(x,y)}
\label{eq:Lp}
\end{equation}
is concave in $p$ whether or not Assumption~3 holds. Because $\partial L_\beta/\partial p(x)=(k_BT/\beta)\,r_p(x)$ and $\sum_xp(x)r_p(x)=1$, the maximizers on the simplex are the points where $r_p(x)$ equals one on the support of $p$ and does not exceed one elsewhere, which is Eq.~(\ref{eq:kkt}). Under Assumption~3, $\sum_xp(x)e^{\lambda s(x,y)}=Z_s\,(K_\beta p)(y)$, which gives Eq.~(\ref{eq:channel}); for the categorical clamp $(K_\beta p)(y)=[1+(e^\lambda-1)p(y)]/(e^\lambda+q-1)$, and setting it equal to $p_T(y)$ gives Eq.~(\ref{eq:deconv}). If outcomes of total teacher probability $p_{\rm rem}$ are removed and $q'$ are kept, equality on the support gives $p^*(x)=[(e^\lambda+q'-1)\,p_T(x)/(1-p_{\rm rem})-1]/(e^\lambda-1)$, which is positive when $p_T(x)/(1-p_{\rm rem})>1/(e^\lambda+q'-1)$. When every outcome carries its own bias, the mean flow is stationary only where the drift of the output distribution vanishes (Appendix~\ref{app:families}). The learned states are therefore the maximizers of $L_\beta$ within the family.

\emph{Vertex.} At $p=\delta_A$, moving a mass $\epsilon$ to B changes $\sum_xp(x)e^{\lambda s(x,y)}$ by $\epsilon[e^{\lambda s(B,y)}-e^{\lambda s(A,y)}]$, so that $\partial_\epsilon\Delta F_\beta(y)=k_BT[e^{-W_{AB}(y)}-1]$ and $\partial_\epsilon\Delta F_{-\beta}(y)=k_BT[e^{W_{AB}(y)}-1]$. Averaging over teacher samples gives the three derivatives of Eq.~(\ref{eq:vertex}), and $e^{-W}-1=-W+(e^{-W}-1+W)$, with $e^{-W}\ge1-W$, gives Eq.~(\ref{eq:vertexsplit}). A concave function on the simplex is maximal at a vertex if and only if its derivatives toward all other vertices are nonpositive. Hence $\delta_A$ is the learned state exactly when the update moves toward no other outcome. The function $\Lambda(\lambda)=\ln\langle e^{-\lambda\Delta s}\rangle_T$ is convex, with $\Lambda(0)=0$ and $\Lambda'(0)=-\langle\Delta s\rangle_T<0$. If some teacher samples favor B, $\Lambda\to\infty$ as $\lambda\to\infty$. It then has a single positive root $\lambda^*$, and the update moves toward B if and only if $\beta>k_BT\lambda^*$.
\section{Hidden units}
\label{app:families}

Let the output be a categorical unit $o$ and let the clamp act on it alone, as $\pm\beta\,[o=y]$. Every learnable parameter $\theta_i$ multiplies a statistic $\phi_i(o,h)$. Because the clamp changes only the marginal of $o$, the conditional distribution of the hidden units given the output is the same in the free phase and in the clamped phases, and $\langle\phi_i\rangle=\sum_cm_i^c\,P(o=c)$ in each of them, with $m_i^c=\langle\phi_i\,|\,o=c\rangle$. The mean drift of every parameter is therefore a weighted copy of the drift $\omega_c$ of the indicator $[o=c]$:
\begin{equation}
\dot\theta_i=\sum_cm_i^c\,\omega_c ,
\label{eq:copy}
\end{equation}
for the one-sided rule, the symmetric rule and the symmetric rule with a skip rule alike. The output marginal is $P(o=c)\propto e^{\zeta_c/k_BT}$ with $\zeta_c=-F_c$, where $F_c$ is the free energy of the machine with its output held at $c$. Since $\partial\zeta_c/\partial\theta_i=m_i^c$,
\begin{equation}
\dot\zeta=M\,\omega,\qquad M_{cc'}=\sum_im_i^c\,m_i^{c'} .
\label{eq:metric}
\end{equation}
For the machine of Sec.~\ref{sec:hidden}, with output biases $b_c$, hidden-to-output weights $W_{kc}$ (statistic $h_k[o=c]$) and hidden biases $a_k$, this is $M=I+\sum_k[{\rm diag}(m_k)^2+m_km_k^{\rm T}]$ with $m_k^c=\langle h_k\,|\,o=c\rangle$. Output biases alone contribute $I$, and hence $M\succeq I$ whenever they are present. The distribution of $o$ is stationary when $\dot\zeta$ is a uniform shift, $M\omega=v\mathbf 1$. Since $\sum_c\omega_c=0$, this gives $v\,\mathbf 1^{\rm T}M^{-1}\mathbf 1=0$, hence $v=0$ and $\omega=0$: the fixed points of the network are those of the bare output, and so are the limit to resolution and the learning transition. The output family itself is unchanged, because the biases alone cover the interior of the simplex for any values of the other parameters.

Only the approach changes. Near the face of the simplex, the kept outcomes $j$ move by a common shift, $(M\omega)_j=v$, and a removed outcome $d$ with $p_d=c_d/t$ obeys $[(M\omega)_d-v]/k_BT=-1/t$. Together with $\sum_c\omega_c=0$ and the drift $\omega_d=-p_d(1-R_d)/\beta$ of the bare output, these linear equations fix the constants $c_d$. For $M=I$ they reduce to Eq.~(\ref{eq:forget}). The constants depend on the learned conditional means $m_i^c$, which are read from the machine itself. On the machine of Sec.~\ref{sec:hidden} the constants agree with the exact mean flow within $2.5\%$ at $t=100$ and $1000$, while the bare-output constant is $2.5$ to $2.7$ times larger. The same construction applies to any exponential family whose clamp acts on the output alone.
\section{Forgetting, the learning transition and the return of forgotten outcomes}
\label{app:kkt}

\emph{Forgetting of a categorical outcome.} With a bias $\theta_c$ on each outcome, the one-sided drift of $\theta_d$ is ${\rm d}\theta_d/{\rm d}t=(p_d/\beta)[r_p(d)-1]$, since $E_TP_\beta(d\,|\,y)=p_d\,r_p(d)$. Near the face of the simplex it is $-p_d(1-R_d)/\beta+O(p^2)$, with $R_d=r_{p^*}(d)<1$ evaluated on the face. Because the drifts sum to zero, the rule conserves $\sum_c\theta_c$, and the kept outcomes, which relax exponentially to their optimum on the face, absorb the loss as a common shift $v=(1/q')\sum_{d'}p_{d'}(1-R_{d'})/\beta$. Hence
\begin{equation}
\frac{{\rm d}\ln p_d}{{\rm d}t}=\frac{\dot\theta_d-v}{k_BT}=-\frac{p_d(1-R_d)+\frac{1}{q'}\sum_{d'}p_{d'}(1-R_{d'})}{\beta k_BT}.
\end{equation}
Substituting $p_d=c_d/t$ and writing $u_d=c_d(1-R_d)/\beta k_BT$ gives $u_d+(1/q')\sum_{d'}u_{d'}=1$, whose solution $u_d=q'/(q'+k)=q'/q$, with $k=q-q'$ the number of removed outcomes, is Eq.~(\ref{eq:forget}). When a single outcome is removed and the others are kept, the gap is
\begin{equation}
1-R_d=\frac{(e^\lambda-1)(e^\lambda+q-1)}{e^\lambda+q-2}\,|\Delta|,
\end{equation}
with $\Delta=p_T(d)-p_{\min}$ the distance of the teacher from the limit~(\ref{eq:floor}), which gives $c_d\propto1/|\Delta|$.

\emph{Normal form near the limit.} Let $\mu_d\ge0$ be the weight of a direction at the face (the probability of a discrete outcome or the variance of a continuous direction), $\eta_d$ its natural parameter and $F_{dd}=\partial\mu_d/\partial\eta_d$ its Fisher information, which scales near the face as $\mu_d^a$, with $a=1$ for a discrete outcome and $a=2$ for a variance. With the parameters moving in natural coordinates, $\dot\eta_d=\partial L_\beta/\partial\eta_d=F_{dd}\,\partial L_\beta/\partial\mu_d$, so $\dot\mu_d=F_{dd}^2\,\partial L_\beta/\partial\mu_d$. Along the face, with the other coordinates at their optimum, $\partial L_\beta/\partial\mu_d=\nu[R_d-1-\kappa\mu_d]+O(\mu_d^2)$ with $\nu>0$, and $\kappa>0$ because $L_\beta$ is concave. Hence
\begin{equation}
\dot\mu_d=-A\,\mu_d^{2a}\,(\mu_d-\mu_d^*),\qquad\mu_d^*=\frac{R_d-1}{\kappa},
\label{eq:normalform}
\end{equation}
with $A>0$. Below the limit ($R_d<1$) the weight decays as $\mu_d\simeq[(2a-1)A|\mu_d^*|\,t]^{-1/(2a-1)}$: as $1/t$ for a discrete outcome and as $t^{-1/3}$ for a variance, with prefactors that diverge as $(1-R_d)^{-1}$ and $(1-R_d)^{-1/3}$ at the limit. On the limit itself the decay is slower, $t^{-1/2}$ for a discrete outcome and $t^{-1/4}$ for a variance. Above it, the weight relaxes to $\mu_d^*\propto\beta-\beta_c$. The exponents do not depend on the parameterization as long as it is regular at the face, whereas the prefactors do (Appendix~\ref{app:families}).

\emph{Continuous outputs.} For a continuous output with $s(x,y)=-|x-y|^2/2$, Assumption~3 holds and $K_\beta(y\,|\,x)$ is a Gaussian of mean $x$ and covariance $(k_BT/\beta)I$; the teacher is thus seen through additive isotropic noise. For a Gaussian output of covariance $C$, Eq.~(\ref{eq:channel}) is $E_T\ln\mathcal N\big(y;0,C+(k_BT/\beta)I\big)$ up to a constant. Its maximum over $C\succeq0$ shares the eigenvectors of the teacher's covariance $\Sigma^*$ and has the eigenvalues $\max(\sigma^{*2}-k_BT/\beta,0)$, which is the solution of probabilistic principal-component analysis with noise variance $k_BT/\beta$~\cite{TippingBishop1999}. A removed direction has $R_d=\beta\sigma_d^{*2}/k_BT$, and its variance decays as $t^{-1/3}$. In a Gaussian machine of five directions the exponent measured over the last decade of $t$ is $0.332$ and $0.335$.

\emph{Return of forgotten outcomes.} The flow forgets easily and recovers slowly. Suppose that the flow has brought an outcome close to zero that the maximum-likelihood state keeps. This outcome grows again only while the removed outcomes around it still decay as $1/t$, and their decay holds it back. For a joint output with many removed states, the return can take longer than any run. On the ten-unit teacher of Fig.~\ref{fig:3}, in the state-by-state family with unit-by-unit clamps at $\beta=0.5\,k_BT$, one such outcome stays below $10^{-5}$ until $t\approx4\times10^4$ and then returns to its maximum-likelihood weight $0.190$. A schedule that lowers the clamp from strong to weak avoids this, because the set of kept outcomes only shrinks along it. With $\beta(t)=\beta_f+(\beta_0-\beta_f)e^{-t/t_s}$ from $2.5$ to $0.25$, the flow on this teacher reaches the maximum-likelihood state for $t_s=100$ and $1000$ in state-by-state, fully visible and restricted Boltzmann families, and it stays at a face of the simplex for $t_s=10$. The simulations of Sec.~\ref{sec:hardware} use such a schedule with $t_s=150$, under which one outcome is still lost at one clamp strength (Appendix~\ref{app:numerics}).
\section{Updates only on errors}
\label{app:gates}

Let a skip rule accept an update with a probability $a_\theta(y)$ that depends only on $y$ and on free samples that do not enter the update. The symmetric rule then has the mean flow $\dot\theta=\sum_yp_T(y)\,a_\theta(y)\,\nabla_\theta G_y$, with $G_y=(k_BT/2\beta)\big[\ln\langle e^{\beta s(\cdot,y)/k_BT}\rangle_0-\ln\langle e^{-\beta s(\cdot,y)/k_BT}\rangle_0\big]$. A parameter $\theta^*$ is therefore a fixed point exactly when it is a stationary point of the objective $\sum_y\tilde p_T(y)G_y(\theta)$ for the reweighted teacher $\tilde p_T\propto p_T\,a_{\theta^*}$. A skip rule that waits for $k$ errors has $a(y)=[1-p_\theta(y)]^k$.

Under Assumption~3 a binary output has $s=s_0+\Delta\,[x=y]$. With $E=e^{\beta\Delta/k_BT}$ and $p=p_1$, $\langle e^{\beta s(\cdot,1)/k_BT}\rangle_0\langle e^{\beta s(\cdot,2)/k_BT}\rangle_0\propto[1+(E-1)p][E-(E-1)p]$, and the same product at $-\beta$ is this expression divided by $E^2$. Hence $G_1+G_2$ is a constant, for any family and any $\beta$, and stationarity requires $\tilde p_T(1)=\tilde p_T(2)$, that is,
\begin{equation}
k\,\ln\frac{p_1}{p_2}=\ln\frac{p_T(1)}{p_T(2)} .
\label{eq:gate}
\end{equation}
On a binary output the symmetric clamp contributes no evidence. All of it comes from the skip rule, which counts the machine's own log-odds $k$ times.
\section{The majority vote, and when the symmetric clamp leaves it}
\label{app:symmetric}

\emph{Infinitesimal clamps.} With unit-by-unit clamps the infinitesimal rule ascends $J(\theta)=m_T\cdot\langle x\rangle_0$, which is bounded by $J^*=\|m_T\|_1$, with equality in the closure of the family only at $p(x^*)=1$, $x^*={\rm sign}\,m_T$. The flow has no stationary point at finite $\theta$, and since $\nabla J\to0$ along it, ${\rm Var}_p(m_T\cdot x)\to0$: the machine concentrates on a level set of $m_T\cdot x$, which is a single vertex for generic $m_T$. Near a vertex $x'$, the relative probabilities $q_e$ of the other states obey, to leading order, $\dot q_e=q_e\sum_fG_{ef}\,g_f\,q_f$. Here $G_{ef}=\Delta\phi_e\cdot\Delta\phi_f$ is the Gram matrix of the excitations, with $\Delta\phi_e=E[\phi\,|\,e]-E[\phi\,|\,x']$, and $g_e=m_T\cdot(e-x')$ are their gains. At a wrong vertex one single flip always has a positive gain, $2|m_{T,i}|$ on a unit where $x'_i\ne x^*_i$, and the question is whether it can grow against the excitations that decay. It always can when the Gram matrix of the excitations has the form $G=D+c\,\mathbf 1\mathbf 1^{\rm T}$ with $D$ positive diagonal and $c\ge0$: an excitation of positive gain then has a payoff strictly above the mean payoff of any group of decaying ones, and no group can hold the machine. Product families ($G=4I$ on single flips), fully visible Boltzmann machines on single flips ($G=4[(n-1)I+\mathbf 1\mathbf 1^{\rm T}]$), state-by-state families and the full Walsh family ($G\propto I+\mathbf 1\mathbf 1^{\rm T}$) satisfy it, and so do restricted Boltzmann machines whose components are symmetric. Whether the condition holds depends on the parameterization, even within one family. In another basis of the full family of two units, for example, the flow stays at a wrong vertex when it starts within $2\%$ of it.

\emph{Symmetric clamps.} The symmetric rule ascends $G_\beta(p)=(k_BT/2\beta)E_T\ln[(K_{+\beta}p)(y)/(K_{-\beta}p)(y)]$, and $G_\beta(\delta_{x^*})=J^*$ exactly for every $\beta$. For product families it collapses onto $x^*$ at any finite $\beta$. In general there are two ways in which $x^*$ stops being the learned state. Locally, the derivative at $\delta_{x^*}$ toward the state flipped on a block $\mathcal B$ of units is proportional to $-\langle\sinh(2bZ_{\mathcal B})\rangle_T$, with $Z_{\mathcal B}=\sum_{i\in\mathcal B}y_ix_i^*$ and $b=\beta/k_BT$. Hence $\delta_{x^*}$ is a local maximum if and only if $\langle\sinh(2bZ_{\mathcal B})\rangle_T>0$ for every block. Because $\langle e^{-\lambda Z}\rangle_T-1=[\langle\cosh\lambda Z\rangle_T-1]-\langle\sinh\lambda Z\rangle_T$, the one-sided threshold of the same block is always lower. At large $\beta$ only blocks on which the teacher's samples agree with $-x^*_{\mathcal B}$ more often than with $x^*_{\mathcal B}$ destabilize the majority vote. Globally, a covering solution can reach $G_\beta>J^*$ elsewhere while $x^*$ remains a local maximum.

\emph{The strip of Fig.~\ref{fig:1}d.} On a categorical output in the state-by-state family, $G_\beta=(k_BT/2\beta)\sum_cp_T(c)\,g(p_c)+{\rm const}$ with $g(p)=\ln\{[1+(e^b-1)p]/[1-(1-e^{-b})p]\}$, whose derivative has the inverse $h(p)=1/g'(p)=[1+4\sinh^2(b/2)\,p(1-p)]/(2\sinh b)$. At a stationary point with support $S$, $p_T(c)=\lambda h(p_c)$ on $S$ and $p_T(c)\le\lambda h(0)$ off it. Because $h$ is symmetric about $1/2$ and
\begin{equation}
\begin{split}
&\sum_{j\in S'}h(p_j)-h\Big(\sum_{j\in S'}p_j\Big)\\
&\quad=\frac{|S'|-1+8\sinh^2(b/2)\sum_{i<j\in S'}p_ip_j}{2\sinh b}>0
\end{split}
\end{equation}
for any set $S'$ of two or more outcomes, the choice $S'=S\setminus\{c\}$ gives $p_T(c)<\sum_{j\in S\setminus\{c\}}p_T(j)\le1-p_T(c)$, and every outcome off the support has a smaller teacher probability than every outcome on it. A stationary state that keeps three or more outcomes therefore requires $\max_cp_T(c)<1/2$, at every $\beta$. For the teacher $(1-3p,p,p,p)$ as $b\to\infty$, $h$ becomes proportional to $p(1-p)$, and the stationary point $\big(\tfrac{3\sigma-1}{2},\tfrac{1-\sigma}{2},\tfrac{1-\sigma}{2},\tfrac{1-\sigma}{2}\big)$ at $p=(1+\sigma)/(12\sigma)$, $2/3<\sigma<1$, is a local maximum. As $\sigma\to1$ it reaches $p=1/6$, where $\max_cp_T(c)=1/2$, and merges with the vertex.

\emph{One-sided clamps.} With unit-by-unit clamps the channel $K_\beta$ is a tensor product of $n$ invertible $2\times2$ matrices, so the one-sided objective is strictly concave in $p$ and its maximizer is unique. The majority vote is that maximizer if and only if $E_T\exp\big(-2b\sum_{i\in S}y_ix^*_i\big)\le1$ for every set $S$ of flipped units, which for a block of $d$ units split $w:(1-w)$ by a noiseless teacher gives Eq.~(\ref{eq:betablock}). When the clamp flips each unit less often than the teacher's own noise does, $p_T$ lies in the image of the channel and the maximizer is the teacher deconvolved.
\section{Finite clamping}
\label{app:finite}

\emph{Identity.} Let $K_\tau$ be the transition kernel of the clamped dynamics over the clamp time $\tau$ and $\hat K_\tau(x\to x')=P_\beta(x')K_\tau(x'\to x)/P_\beta(x)$ its time reversal, with $\hat K=K$ for reversible dynamics. Since $P_0=P_\beta u/\langle u\rangle_\beta$ with $u=e^{-bs}$,
\begin{equation}
\rho_\tau(x)=\sum_{x'}P_0(x')K_\tau(x'\to x)=P_\beta(x)\,\frac{(\hat K_\tau u)(x)}{\langle u\rangle_\beta},
\end{equation}
which is Eq.~(\ref{eq:finiteclamp}). The update is then $U_\tau=\langle\phi(x_0)[u(\hat x_\tau)-u(x_0)]\rangle_\beta/\langle u\rangle_\beta$. Three facts are used: the free phase samples $P_0$, the clamp adds $-\beta s$ to the energy, and the clamped dynamics preserves $P_\beta$. Hidden units are arbitrary, and a nonreversible sampler, such as a sequential Gibbs sweep, enters through its reversed sweep.

\emph{Spectral form.} For reversible dynamics let $(-\lambda_k,\psi_k)$ be the eigenpairs of the clamped generator in $L^2(P_\beta)$. Then
\begin{subequations}
\begin{align}
U_\tau&=\sum_{k\ge1}\big(1-e^{-\lambda_k\tau}\big)U^{(k)},\\
U^{(k)}&=-\frac{\langle\phi\psi_k\rangle_\beta\langle\psi_ku\rangle_\beta}{\langle u\rangle_\beta},\\
\sum_kU^{(k)}&=\langle\phi\rangle_\beta-\langle\phi\rangle_0 .
\end{align}
\end{subequations}
An eigenmode with $\lambda_k\tau\gg1$ delivers its share of the equilibrium signal, whereas an eigenmode with $\lambda_k\tau\ll1$ delivers $\tau$ times the initial probability flux it carries.

\emph{Optimality conditions at a finite clamp time.} Because $P_\beta(x)/P_0(x)=e^{bs(x,y)}\langle u\rangle_\beta$, the ratio of Eq.~(\ref{eq:kkt}) becomes
\begin{equation}
r_\tau(x)=E_T\,\frac{\rho_\tau(x\,|\,y)}{P_0(x)}=E_T\,E_x\Big[e^{\,b[s(x,y)-s(\hat x_\tau,y)]}\Big],
\label{eq:rtau}
\end{equation}
which is the Boltzmann factor of the clamp energy lost along the clamped trajectory from $x$, averaged over the dynamics and the teacher. It equals $r_p(x)$ as $\tau\to\infty$ and one at $\tau=0$. For an exponential family the learned state satisfies $E_T\langle\phi\rangle_{\rho_\tau(\cdot|y)}=\langle\phi\rangle_0$; for a fully expressive family, $r_\tau=1$ on the support.

\emph{The three rules, and why the update is not a gradient.} The symmetric rule applies the identity on both sides, with $u_\pm=e^{\mp bs}$, and the free phase never enters. The infinitesimal rule is $(1/k_BT){\rm Cov}_0\big(\phi,(1-e^{\tau\mathcal L_0})\bar s\big)$ with $\bar s=E_Ts$. The finite clamp time multiplies each eigenmode by a different factor $1-e^{-\lambda_k\tau}$, and the rates $\lambda_k$ depend on $\theta$. The update is therefore in general not a gradient. In general
\begin{subequations}
\begin{align}
U_\tau&=k_BT\,\nabla_\theta\big[b\langle s\rangle_0+W_{\rm diss}(\tau)\big]+R_\tau,\\
R_\tau&=k_BT\sum_x\partial_\theta\rho_\tau(x)\,\ln\frac{\rho_\tau(x)}{P_\beta(x)}.
\end{align}
\end{subequations}
Here $W_{\rm diss}(\tau)=D_{\rm KL}(P_0\|P_\beta)-D_{\rm KL}(\rho_\tau\|P_\beta)$ is the contrastive-divergence functional of Ref.~\cite{Hinton2002} with model and data exchanged, and $R_\tau$ is the counterpart of the term that contrastive divergence drops. The updates of contrastive divergence are likewise not gradients~\cite{SutskeverTieleman2010}. On a machine with ten parameters under Metropolis dynamics at $b=1$, the largest component of $U_\tau$ is $0.047$ and $0.33$, but that of $R_\tau$ is $0.65$ and $0.63$, at $\tau=0.3$ and $3$.

\emph{Outcomes one step away.} At the vertex $p=\delta_A$, $P_\beta(\cdot\,|\,y)=\delta_A$ for every $y$. A trajectory started from an outcome B reached in one step can only make that step, at rate $\Gamma$, and it is accepted with probability one whatever $y$ is. Hence $\hat x_\tau=A$ with probability $1-e^{-\Gamma\tau}$ and $\hat x_\tau=B$ otherwise. Equation~(\ref{eq:rtau}) then gives Eq.~(\ref{eq:onestep}), exactly.

\emph{Categorical outputs under pairwise dynamics.} Let a rare outcome R sit on the face, with uniform proposals and an acceptance function that tends to one at infinite odds, as for Metropolis and Barker dynamics. The probability of leaving R within the clamp time, $e_\tau=1-e^{-\Gamma_R\tau}$, does not depend on $y$, and
\begin{equation}
r_\tau(R)-1=e_\tau\Big[p_T(R)(e^b-1)-(1-e^{-b})\sum_{y\ne R}p_T(y)\,c_y(\tau)\Big],
\end{equation}
with $c_y(\tau)$ the probability that a trajectory that has left R ends the clamped phase at $y$ under the clamp $y$. The limit to resolution is therefore at the odds $p_T(R)/[1-p_T(R)]=e^{-b}\sum_{y\ne R}\tilde p_T(y)c_y(\tau)$, with $\tilde p_T(y)=p_T(y)/[1-p_T(R)]$. As $\tau\to0$ the first step lands uniformly, $c_y=1/(q-1)$, and the limit is $1/[1+(q-1)e^b]$; as $\tau\to\infty$, $c_y$ is the clamped occupation and the limit is Eq.~(\ref{eq:floor}). A heat bath on the whole unit draws $P_\beta(\cdot\,|\,y)$ in one step, so its limit does not depend on the clamp time.
\section{Learned barrier and kept modes}
\label{app:pinning}

\emph{The learned barrier.} Let the teacher have two mirror modes of equal weight, sharp and noiseless, and let the machine's parameters set the depth of its two modes. In a sharp mode each unit is flipped against the mode independently with a small probability. A clamp aligned with the mode multiplies the odds of such a flip by $e^{-2b}$, and an opposing clamp multiplies them by $e^{2b}$. Under an opposing clamp the machine is carried to the other mode within the clamp time with probability $f$, after which the clamp is aligned with it. The one-sided update of the statistic that measures the depth of the modes is therefore proportional to
\begin{equation}
\tfrac12\big(1-e^{-2b}\big)+\tfrac12\big[f\big(1-e^{-2b}\big)-(1-f)\big(e^{2b}-1\big)\big],
\end{equation}
which vanishes at $f^*=\tanh b$, Eq.~(\ref{eq:pin}). Transport between sharp modes under the opposing clamp is a single exponential, $f=1-e^{-\lambda_1\tau}$, which gives Eq.~(\ref{eq:crossing}). On a Curie--Weiss machine of $n$ units, $\ln(1/\lambda_1)$ grows with the coupling $J$ as $Jn^2/2$, and the learned coupling therefore grows as $(2/n^2)\ln\tau$.

\emph{Large machines.} The modes stay sharp under the opposing clamp only while the clamp barely moves the mode in which the machine is held. In mean field, a mode of magnetization $m$ held against a clamp $b$ per unit has the free energy $f(m)=-Km^2/2+bm-s(m)$ per unit, in units of $k_BT$, with $K=nJ$ and $s$ the binary entropy, and it is metastable only above the spinodal $K_s$ given by $K_s(1-m_s^2)=1$ and ${\rm artanh}\,m_s=K_sm_s-b$; at $b=0.5$, $K_s=1.953$. Near the spinodal the barrier against the clamp is $n\,c\,(K-K_s)^{3/2}$ with a constant $c$, the generic form at a saddle-node, so that the learned condition, a barrier of $k_BT\ln\tau$ up to a constant, gives Eq.~(\ref{eq:spinodal}). The barrier between the modes of the free machine, $n[f_0(0)-f_0(m_0)]$, where $f_0$ is $f$ at $b=0$ and $m_0$ its minimum, has the derivative $nm_0^2/2$ with respect to $K$, so that it grows with $\ln\tau$ at the rate $m_0^2/(3c\sqrt{K-K_s})\propto(n/\ln\tau)^{1/3}$. In Curie--Weiss machines of 64 to 1024 units, $n(K-K_s)^{3/2}$ is linear in $\ln\tau$ to within the line width of Fig.~\ref{fig:4}c, with a slope that settles as $n$ grows. The original propagator of the master equation, which symmetrizes the generator with $P_\beta^{1/2}$, loses its accuracy for $n\gtrsim64$, because the opposite mode under the clamp carries a probability of order $e^{-2bnm}$; we propagate instead with a matrix exponential at a small step followed by repeated squaring, and we checked the learned couplings with a Krylov propagator of the initial distribution (Appendix~\ref{app:numerics}).

\emph{Force balance.} For any family whose modes carry a hidden label, and any reversible single-site dynamics, the spectral form of Appendix~\ref{app:finite} splits the update into a part that acts within the modes and a sum over slow eigenmodes weighted by $1-e^{-\lambda_k\tau}$. Projected on the direction that deepens the modes, stationarity requires that the weighted mean $\bar w$ of the factors $1-e^{-\lambda_k\tau}$ of the slow eigenmodes equal the static ratio $\zeta$ of the force that merges the modes to the force that separates them, $\bar w=\zeta$. For a single slow eigenmode this reads $\lambda_1\tau=-\ln(1-\zeta)$. At the sharp end, for a teacher whose modes have magnetization $m_0\ge\tanh b$ per unit, this gives $f^*=\tanh b/m_0$. At the merging end, where the learned modes have zero depth, linear response gives the clamp time below which the modes merge, independent of $b$. Between the two ends $\zeta$ has no closed form.

\emph{Asymmetric teachers.} When the teacher's modes have weights $w_\pm$, their learned weights $\pi_\pm$ follow from the balance of the fluxes carried between them within the clamp time, $w_+\pi_-f_{-\to+}=w_-\pi_+f_{+\to-}$. If each mode has its own depth, the sharp-end balance gives $\pi_+-\pi_-=m_T/\tanh b$ for $|m_T|<\tanh b$, which is the unit marginal deconvolved by its own channel. If the modes share their depth, as in a Curie--Weiss machine of eight units, a teacher of weights $0.6$ and $0.4$ is learned at $b=0.5$ with a majority weight that grows from $0.71$ to $0.76$ as $\tau$ grows from $10^3$ to $10^6$. The balance in the limit of large $\ln\tau$ gives $0.81$, against $0.72$ with independent depths and $0.60$ at $\tau=\infty$. The balance assumes sharp modes. In machines of 64 to 1024 units at the same clamp times, which learn near the spinodal, the majority weight lies between $0.61$ and $0.68$, closer to the teacher's $0.60$ the larger the machine, and it grows only slowly with $\tau$.

\emph{Kept modes.} When the clamp time limits the learned barrier, the minority mode B receives mass only through transport within the clamp time, and the depth of the majority mode A balances to zero outflow on each unit that tells A from B. If the teacher sample flips unit $i$ of A with probability $q_i$, the balance on that unit has a solution with finite barrier only if $q_ie^{2b}+(1-q_i)e^{-2b}>1$. Otherwise the barrier grows, the transport $f$ vanishes and B is removed. With $m_{T,i}=1-2q_i$, the teacher's magnetization of unit $i$ along A, this is Eq.~(\ref{eq:survival}). At equilibrium a sharp minority mode is kept if $w_Be^{2bd}>w_A$. The finite clamp time replaces the codeword by each unit separately, which makes the condition $d$ times more demanding in $b$. On three-mode teachers the limiting weights are not given by this two-mode balance.
\section{Numerical methods and data}
\label{app:numerics}

\emph{Exact computations.} The small machines were enumerated exactly, and their mean flows were integrated with LSODA. The Curie--Weiss machines were reduced to their magnetization, and their master equations were solved exactly. Finite clamp times were evaluated with the transition kernels of heat-bath, Metropolis and Barker dynamics. For the Curie--Weiss machines of 64 to 1024 units, the clamped distribution after the time $\tau$ is computed by a matrix exponential at a small step followed by repeated squaring, with the rows renormalized; at $n=16$ to $64$ it agrees with a 60-digit reference to machine precision. The symmetric learned state is the root of the update of $J$ at $h=0$, and the asymmetric one is found by damped Newton steps with continuation in $\tau$, from several starting points at $n=256$. At $n=256$ and $1024$, an independent Krylov propagation of the initial distribution gives an update that changes sign at the same coupling.

\emph{Elastic networks and the D-Wave machine.} The elastic network of 64 nodes was generated with the physical\_learning code~\cite{AndrejevicCode}; its learning rule and mean flow are ours, with the Gaussian averages of both phases evaluated exactly at $k_BT/\beta=1$. The learned variances agree with the truncated ones, and those of the removed directions decay toward zero over the run. The final parameters of the fully connected $784$--$120$--$40$ network of Ref.~\cite{Laydevant2024}, trained on the D-Wave machine for four seeds, are archived on Zenodo (record 10690111). We read them from the archive and took the energy, the nudge and the update from the authors' code. The change of the energy difference between the output patterns of two classes after one update was computed in closed form. Of the 31 training samples that the machine answers wrongly in these parameters, 24 have a local field on the first output unit that the clamp has to flip larger than the clamp strength, and an update that reaches the target changes the energy difference by 30 to 68, against a typical 10 to 13.

\emph{Simulated scans.} The networks of Sec.~\ref{sec:hardware} are sampled by sequential heat-bath sweeps at $k_BT=1$. Each learner keeps one persistent free chain per teacher sample of an update~\cite{Tieleman2008}. The free chains advance five sweeps between updates, and the clamped phase copies the free state and runs five sweeps with the clamp on. Updates draw from the 4000 teacher samples with replacement, at a learning rate $\alpha=0.005$. In the six-spin data set, the four outcomes have the frequencies $0.509$, $0.270$, $0.162$ and $0.059$. The prediction follows from the frequencies by iterating $p\leftarrow p\,r_p$, with the ratio $r_p$ of Eq.~(\ref{eq:kkt}). Learned probabilities are the exact output marginals of the learned parameters, averaged over the last tenth of a run and over eight learners for six spins and four for twelve. Runs end at $t=600$ for six spins and at $t=1000$ for twelve.

The twelve-spin teacher is drawn from a Dirichlet distribution with parameter $0.6$. The clamp follows $\beta(t)=\beta+(2.5-\beta)\,e^{-t/150}$, a strong-to-weak schedule (Appendix~\ref{app:kkt}). Under this schedule the equilibrium flow removes one outcome at $\beta/k_BT=1.0$ that the prediction keeps; with the time constant doubled, it keeps it. The thresholds of Fig.~\ref{fig:5}b are interpolated linearly between the simulated clamp strengths, and their bars are the standard error of the learned probability divided by the slope at the crossing. The scan with a clamped phase of 200 sweeps covers twelve clamp strengths between $0.3$ and $1.5$, and its free chains advance twenty sweeps between updates. 

The restricted Boltzmann machine of Fig.~\ref{fig:5}d has the energy $-b\cdot x-c\cdot h-x^{\rm T}Wh$ with four output and 100 hidden spins, and all of $b$, $c$ and $W$ are learned. It uses the teacher, the prediction, the schedule, the learning rate and the number of teacher samples per update of the twelve-spin scan. A sweep updates the outputs given the hidden units and then the hidden units given the outputs, which on a bipartite machine is a sequential heat-bath sweep. The free chains advance five sweeps between updates, and the clamped phase runs five or 50 sweeps. Learned probabilities are the exact output marginals, with the hidden units summed out, averaged over the last tenth of the run and over four learners for five sweeps and two for 50. The exact equilibrium flow sums the hidden units out in both phases and is integrated with LSODA; an independent implementation from other initial parameters reaches the same distribution. The undelivered fraction on this machine is computed on the 16-state chain of the outputs to which the clamped phase reduces, with its kernel estimated by sampling the hidden units. The field of the hidden layer on an output unit is $b_i+\sum_jW_{ij}h_j$, evaluated on the persistent chains of the trained machines; its median over chains and output units lies between $21$ and $46\,k_BT$ for clamps up to $0.8\,k_BT$ and between $7$ and $18\,k_BT$ for $0.9$ to $1.5\,k_BT$, and nearly every output is aligned with it.

The undelivered fraction of Sec.~\ref{sec:finiteupdate} is evaluated exactly, with $\phi$ all spins and all products of two spins and $E_T$ over the labels of the data set. For each label, the clamped phase starts from the free equilibrium distribution, and the heat-bath sweeps act on the full distribution of the network. The clamp time that equilibrium learning requires (Sec.~\ref{sec:clamptime}) is the time after which less than 1\% of the update is undelivered, interpolated between the computed clamp times. The slowest relaxation time of Sec.~\ref{sec:clamptime} is $-1/\ln|\lambda_2|$ sweeps, where $\lambda_2$ is the eigenvalue of second largest modulus of the operator of one sweep of the clamped phase, for the label with the slowest relaxation. The seven-spin flows use the schedule, the learning time and the scale of the initial parameters of the twelve-spin scan, and their clamped phase is the distribution after 5 to 320 sweeps with the clamp on, started from the free equilibrium. Because the seven-spin flow with equilibrium phases is still up to $0.04$ from the prediction at the end of the run, Fig.~\ref{fig:5}c measures distances from this flow, and from the equilibrium flow of the twelve-spin network for the sampled learners. The shaded band in Fig.~\ref{fig:5}c is the sampling error of the latter distances, between $0.008$ and $0.024$.

\emph{Figure details.} In Fig.~\ref{fig:1}d, the line applies to the rarest outcome of any teacher whose other outcomes are all kept, and the labels ``most likely outcome'' refer to the teacher family $(1-3p,p,p,p)$. In Fig.~\ref{fig:3}, the teacher modes have weights 0.45, 0.35 and 0.20 and per-unit noise 0.05, and the majority vote lies two units from $c_1$ and from $c_3$ and four from $c_2$. The restricted Boltzmann machine has one four-state categorical hidden unit and starts from small random parameters. The skip rule omits the update when the free sample equals the teacher sample on all ten units, and the symmetric clamps have $\beta/k_BT=0.1$, $0.75$ and $2.5$. The mass of a mode is the probability of the states closer to its center than to the other two. At fixed strengths of $0.5$ and $1.0\,k_BT$, the one-sided flow from small random parameters loses the third mode, whose mass is $0.002$ and $0.04$ at $t=10^4$ and unchanged at $t=10^5$; started from the teacher's parameters, it keeps the three modes. In panel (d), the centers of the $n=200$ teacher are drawn at random, with the weights and noise of (a), and the majority vote lies 36, 44 and 61 units from them. Both phases are computed exactly, unit by unit, the teacher average uses 2000 teacher samples, and the fourth hidden state starts with weight $10^{-6}$. In Fig.~\ref{fig:4}, the Curie--Weiss machines have 8 and 16 units, with heat-bath and Metropolis dynamics, and 64 to 1024 units, with heat-bath dynamics; the mixture-of-products machine of panel (a) has 6 units. Panel (d) uses two-mode teachers with weights 0.6/0.4 and 0.8/0.2, one of them with flip noise 0.05, on the Curie--Weiss machine of 8 units and the mixture-of-products machine of 4 units, and a three-mode teacher with weights 0.5, 0.3 and 0.2 on a mixture-of-products machine of 4 units, at $\beta/k_BT=0.55$ and $0.9$; the dashed line is for two noiseless modes. A mode counts as kept when its weight at the longest clamp time computed, between $10^3$ and $10^6$ sweeps, exceeds $0.05$. The clamp times of Fig.~\ref{fig:4} are in sweeps, with each unit updated at unit rate.

\emph{Data and code.} Scripts that reproduce every number and figure, and the data they generate, are available to the editors and referees, and will be deposited in a public repository on publication. Claude Opus 4.6 (Anthropic) assisted in writing, revising and running the simulation code. Its use is described in the AI Use Disclosure.

\end{document}